\documentclass[a4paper, 11pt]{elsarticle}

\usepackage[utf8]{inputenc}
\usepackage[margin=2.5cm,includefoot]{geometry}
\usepackage{microtype}
\usepackage{setspace}
\usepackage[dvipsnames]{xcolor}
\usepackage{graphicx}
\usepackage{float}
\usepackage{placeins}
\usepackage{needspace}
\usepackage{fancyvrb}

\usepackage{booktabs}
\usepackage{tabularx}
\usepackage{array}
\usepackage{multirow}
\usepackage[flushleft]{threeparttable}
\usepackage{tablefootnote}

\usepackage{amsmath,amsfonts,amsthm,bm}
\usepackage{siunitx}
\usepackage{gensymb}
\usepackage{xfrac}
\usepackage{textcomp}

\usepackage{algorithm}
\usepackage{algpseudocode}
\usepackage{enumitem}

\usepackage[hidelinks]{hyperref}

\makeatletter
\def\BState{\State\hskip-\ALG@thistlm}
\makeatother

\newcommand{\lum}[1]{#1}

\newcommand{\ph}[1]{$\langle$\textit{#1}$\rangle$}

\newcommand{\aishadel}[1]{}

\makeatletter
\@ifundefined{absbox}{%
  \@ifundefined{highlights}{\newenvironment{highlights}{\par\noindent\textbf{Highlights}\begin{itemize}}{\end{itemize}}}{}%
}{%
  \newsavebox{\w@hlbox}%
  \let\highlights\@undefined\let\endhighlights\@undefined
  \newenvironment{highlights}{\global\setbox\w@hlbox=\vbox\bgroup\hsize=\textwidth\noindent\textbf{Highlights}\par\begin{itemize}}{\end{itemize}\egroup}%
  \renewenvironment{abstract}{\global\setbox\absbox=\vbox\bgroup\hsize=\textwidth%
    \ifvoid\w@hlbox\else\unvbox\w@hlbox\par\medskip\hrule\vskip12pt\fi
    \noindent\unskip\textbf{Abstract}\par\medskip\noindent\unskip\ignorespaces}{\par\egroup}%
}
\makeatother

\begin{document}
\begin{frontmatter}
\biboptions{numbers,sort&compress}

\title{Weights2Fix: Training-free maintenance of infrastructure segmentation networks by an LLM agent that edits their weights}
\author[usyd]{Aisha Ajmal}
\author[usyd,unsw]{Elyas Asadi Shamsabadi}
\author[usyd]{Luming Shen}
\author[usyd]{Daniel Dias-da-Costa\corref{cor1}}
\ead{daniel.diasdacosta@sydney.edu.au}
\cortext[cor1]{Corresponding author.}
\address[usyd]{School of Civil Engineering, The University of Sydney, Sydney, NSW 2006, Australia}
\address[unsw]{Climate Change Research Centre, University of New South Wales, Sydney, NSW 2052, Australia}

\begin{highlights}
\item \lum{An LLM agent maintains inspection networks in service by editing their weights}
\item The agent restored 73\% of 131 damaged networks versus 14\% for a rule-based repair
\item Sandboxed edits are logged, budgeted and replayed exactly, making repairs auditable
\item The agent beat random search in 181 of 225 cases at the same evaluation budget
\item Tests spanned 11 datasets covering infrastructure, disaster damage and land cover
\end{highlights}

\begin{abstract}
Segmentation networks deployed to inspect civil infrastructure lose accuracy when their weights are corrupted, compressed for edge devices or exposed to new imaging conditions, and retraining is often impractical on site. This paper proposes Weights2Fix, a \lum{unified and auditable} framework \lum{for maintaining such networks, in which a large language model (LLM) agent edits their weights} without gradients, in a sandbox that logs and replays every edit. Weights2Fix was assessed on five tasks across eleven infrastructure, disaster and land-cover datasets. The agent restored 73\% of 131 damaged networks, against 14\% for a rule-based repair, retained more accuracy than training-free quantisation and pruning in most cases and, given normalisation recalibration as a tool, was the best adaptation method in 19 of 30 cases, using a small set of labelled images of the new condition. It outperformed an equal-budget random search in 181 of 225 cases, but barely improved healthy, well-trained networks.
\end{abstract}

\begin{keyword}
Large language models \sep Agentic AI \sep Neural network weight editing \sep Semantic segmentation \sep Model repair \sep Civil infrastructure \sep Structural health monitoring
\end{keyword}

\end{frontmatter}
\newpage

\section{Introduction}

\noindent Vision-based inspection and structural health monitoring, and civil engineering more broadly, increasingly rely on deep learning (DL) models that segment images at the pixel level~\cite{Spencer2019Advances,Koch2015Review,Dong2021SHMReview,Paneru2021CVReview}. Such models delineate building components for digital records~\cite{Wong2024HBD}, corrosion on steel bridges~\cite{Bianchi2022Datasets,Bianchi2021CorrosionData}, defects on concrete, asphalt and sewer pipes~\cite{AsadiShamsabadi2022ViT,Yang2020FPHBN,Liu2019DeepCrack,Benz2022S2DS,Wang2020PipeCRF,Zhou2022SewerSeg}, construction waste~\cite{Sirimewan2025CDW} and railway scenes~\cite{Zendel2019RailSem19}. They also map flood, hurricane and landslide damage after natural disasters~\cite{Rahnemoonfar2021FloodNet,Rahnemoonfar2023RescueNet,Ji2020Landslides} and land cover~\cite{Wang2021LoveDA}. Across these applications, accurate segmentation supports timely decisions: early detection of defects and deterioration can prevent costly repairs and reductions in service life~\cite{Koch2015Review,Mohan2018CrackReview,Dong2021SHMReview}, while rapid mapping of damage after a natural disaster guides emergency response and recovery~\cite{Rahnemoonfar2021FloodNet,Rahnemoonfar2023RescueNet}. Segmentation networks now achieve high accuracy on public benchmarks when trained and tested under controlled conditions~\cite{AsadiShamsabadi2022ViT}.

Nonetheless, a trained network is only the starting point of its service life. Take a network that finds defects in bridge images. It may later be used on drone or phone-camera images, on photos taken in poor light, or after being compressed for a low-power device, and its accuracy may drop each time. The asset owner, meanwhile, may have neither the original training data nor the expertise to retrain it. In practice, segmentation models are increasingly deployed on tablets, drones and other edge devices, where memory, computation and energy are limited~\cite{Howard2017MobileNets,Han2016DeepCompression,Yang2024Quantization,PantojaRosero2025XR}. Their weights may be corrupted, for example by bit flips in device memory caused by hardware faults or radiation~\cite{Li2017ErrorPropagation}, by errors when the model file is converted, transferred or loaded onto a device, or by deliberate attacks that alter only a few bits~\cite{Rakin2019BFA,Hong2019TerminalBrainDamage}. The networks are also often compressed to a few bits or pruned to fit the device~\cite{Jacob2018Quantization,Han2016DeepCompression,Wei2025Pruning}, and exposed to images taken under lighting conditions, resolutions, surfaces or scenes that differ from the training data~\cite{Hendrycks2019Corruptions,Weng2023Adaptation,Shan2025CrossDomain,AlSameai2026DMSRCrack}. Even a healthy network may perform below its potential, for example when its outputs are poorly calibrated~\cite{Guo2017Calibration} or its training was cut short by limited computing resources, and multi-class networks can fail in more ways than binary ones, for example by confusing two classes or missing a rare class~\cite{Sudre2017GDL}. In infrastructure applications, such losses have practical consequences: a network that misses defects or misclassifies damaged buildings can lead to undetected defects, misdirected inspections or delayed emergency response~\cite{Koch2015Review,Rahnemoonfar2021FloodNet,Rahnemoonfar2023RescueNet}. Retraining or fine-tuning can require data, computing resources and expertise that are difficult to obtain on site~\cite{Wang2018DASurvey}.

In this regard, a number of data-free or data-light techniques have been developed, including statistics recalibration of normalisation layers, rule-based quantisation and magnitude-based pruning~\cite{Li2018AdaBN,Nagel2019DFQ,Li2017PruningFilters}. These techniques are fast and inexpensive; yet each of them follows a fixed recipe that targets one specific kind of problem. They cannot diagnose why a network fails, nor combine several corrective actions when the problem does not match their assumptions. Similar shifts from hand-designed rules to learned methods have occurred elsewhere in machine learning~\cite{Clune2019AIGA}. Hand-crafted image features gave way to features learned by convolutional networks~\cite{Dalal2005HOG,Krizhevsky2012AlexNet}, manually designed architectures to those found by neural architecture search~\cite{Elsken2019NAS}, and, most recently, agents based on large language models (LLMs) have begun to design other agents and to carry out parts of the research process themselves~\cite{Hu2025ADAS,Lu2024AIScientist}. The maintenance of trained networks, however, still relies largely on hand-designed rules.

Meanwhile, LLMs, including commercial models such as GPT-4~\cite{OpenAI2023GPT4}, Gemini~\cite{GeminiTeam2023} and Claude~\cite{Anthropic2026Opus55}, and open-weight models such as Llama~\cite{Touvron2023Llama2}, have shown the ability to reason over technical information, write and execute code, and act as autonomous agents that use tools to complete multi-step tasks~\cite{Yao2023ReAct,Schick2023Toolformer,Wang2024AgentSurvey}. Recent work has shown that an LLM can read and edit the weights of a trained network directly, without gradients~\cite{Takehi2026WeightSpace}. \lum{Building on this capability, this study introduces Weights2Fix, a unified, auditable and resource-constrained framework for the lifecycle maintenance of AI-enabled infrastructure inspection systems, in which an LLM agent maintains trained segmentation networks in service by editing their weights, without retraining.} The contributions are as follows:
\begin{enumerate}
   \item A \lum{unified} framework \lum{for maintaining deployed inspection networks over their service life,} in which an LLM agent diagnoses and corrects a trained segmentation network by editing its weights, inside a sandbox that blocks training, budgets every evaluation and replays every edit exactly, so that each change can be audited.
  \item To the authors' knowledge, the first assessment of such an agent on the range of problems a deployed network meets in service, namely damaged weights, low-bit quantisation, compression, new imaging conditions and further improvement, across eleven infrastructure, disaster and land-cover datasets.
  \item A comparison with training-free techniques and with a random search given the same evaluation budget, which tests whether the agent's gains come from more than the evaluations it uses.
  \item An analysis of where the agent fails and of how an adapted network should be used, which informs its deployment in practice.
\end{enumerate}

\section{Background and research significance}\label{sec:background}

\subsection{Deep learning for infrastructure image segmentation}

\noindent Early deep learning approaches to defect detection used convolutional neural networks (CNNs) to classify small image patches as damaged or intact~\cite{Cha2017CrackCNN}. Fully convolutional networks (FCNs) made it possible to assign a label to each pixel~\cite{Long2015FCN,Dung2019FCNCrack}. Encoder-decoder architectures such as U-Net~\cite{Ronneberger2015UNet,Liu2019UNetCrack}, SegNet~\cite{Badrinarayanan2017SegNet} and DeepLabv3+~\cite{Chen2018DeepLabV3plus} improved the recovery of spatial detail, and later variants introduced nested skip connections and attention gates~\cite{Zhou2018UNetPP,Oktay2018AttentionUNet}. Vision transformers~\cite{Dosovitskiy2021ViT} and hybrid CNN-transformer models incorporated information from more distant parts of the image to delineate thin structures~\cite{Liu2021CrackFormer} and improve robustness to noise~\cite{AsadiShamsabadi2022ViT}. Alongside these developments, compact models were designed for real-time inspection on limited hardware~\cite{Choi2020SDDNet,Mohammed2026CrackSegGWD} or trained by distillation from a larger network~\cite{Zheng2024KD}, and neural architecture search has been used to identify a compact segmentation network for an embedded device~\cite{Wang2026LiteCrackNAS}.

Public datasets have supported the evaluation of segmentation models across a range of tasks. Examples include structural defect segmentation on S2DS~\cite{Benz2022S2DS}, corrosion mapping on steel bridges~\cite{Bianchi2021CorrosionData}, building components on HBD~\cite{Wong2024HBD}, post-disaster scene segmentation on FloodNet~\cite{Rahnemoonfar2021FloodNet} and RescueNet~\cite{Rahnemoonfar2023RescueNet}, and cracks on CRACK500~\cite{Yang2020FPHBN} and DeepCrack~\cite{Liu2019DeepCrack}. These benchmarks provide a common basis for comparing models on each task. Their test images, however, are often collected under conditions similar to those of the training images, so it remains unclear how well the models perform when inspection conditions change after deployment~\cite{Zhang2025CrackReview,Lin2022DARDD,Wang2018DASurvey,Weng2023Adaptation,Shan2025CrossDomain}.

\subsection{Maintaining trained networks without retraining}

\noindent Several techniques adapt a trained network to new imaging conditions. Re-estimating normalisation statistics on images from the new domain requires no gradients~\cite{Li2018AdaBN} and can improve robustness to common image corruptions even when only a test batch is available~\cite{Schneider2020CovariateShift,Nado2020PredictionTimeBN}. Other methods use gradients to update normalisation parameters by minimising prediction entropy~\cite{Wang2021Tent} or to adapt the feature extractor using information maximisation and pseudo-labelling~\cite{Liang2020SHOT}. At the output, predicted probabilities can be rescaled to improve calibration~\cite{Guo2017Calibration}, and a few labelled images can be used to tune decision thresholds or class biases. In infrastructure inspection, the number of labelled images needed has been reduced by semi-supervised learning~\cite{AsadiShamsabadi2024SemiSup} and by few-shot pipelines built on frozen foundation models~\cite{Shim2026FewShot}, although both still rely on gradient-based training.

For deployment on edge devices, post-training quantisation reduces weight precision~\cite{Nagel2021WhitePaper,Yang2024Quantization}. Its effects can be mitigated by equalising weight ranges and correcting bias~\cite{Nagel2019DFQ}, or by learning how to round each weight on a small calibration set~\cite{Nagel2020AdaRound}. Structured pruning removes channels with small weights~\cite{Li2017PruningFilters} and propagates those removals through dependent layers~\cite{Fang2023DepGraph}. The pruning ratio can be learned for each layer~\cite{He2018AMC}, and fine-tuning or knowledge distillation can recover accuracy after compression~\cite{Li2017PruningFilters,Han2016DeepCompression,Wei2025Pruning}. For damaged weights, RADAR checks groups of weights against checksums recorded before deployment and zeros any group with a mismatch to limit accuracy loss from bit flips~\cite{Li2021RADAR}. When the cause of a performance loss is unclear, choosing which correction to try first remains an open question.

\subsection{LLM agents acting on models}

\noindent LLM-based agents can plan, write code and call tools to complete complex tasks~\cite{Yao2023ReAct,Schick2023Toolformer,Wang2024AgentSurvey}. In machine learning, they have been used to design architectures, tune hyperparameters and run experiments~\cite{Hu2025ADAS,Lu2024AIScientist}. In these applications, however, the agent acts on the model indirectly, by writing the code that defines or trains it, and gradient-based training still produces the weights. In infrastructure inspection, multimodal LLMs have been used to classify cracks in images directly~\cite{Wang2025MLLMCrack}, an LLM-based agent has coordinated crack detection, measurement and severity assessment~\cite{Abdallah2026CrackAgent}, and LLMs have adapted the parameters of an expert-designed segmentation pipeline for tunnel-lining point clouds as conditions changed, without labels from the deployment site~\cite{Tao2027R4Tun}.

Direct changes to the parameters of trained models have been studied mainly for language models, for example to modify stored facts~\cite{Meng2022ROME} or to combine task-specific weights by adding and subtracting them~\cite{Ilharco2023TaskArithmetic}. Networks can also be trained to read the weights of other networks, but they need many trained examples and work only for the architectures they were trained on~\cite{Navon2023DWS}. LLM agents have also been given tools to experiment on vision models in order to explain them~\cite{Shaham2024MAIA}, but such agents study a network rather than maintain it.

Most recently, Takehi et al.~\cite{Takehi2026WeightSpace} showed that a general-purpose LLM agent can read and edit the weights of neural networks directly from a plain-language goal, without gradients, and termed this emerging concept weight-space programming. The agent repaired a failing reinforcement-learning control policy, wrote small game-playing networks from scratch and, by editing 0.016\% of the weights of a 0.8-billion-parameter language model, raised its MATH-500 accuracy from 7.9\% to 48.1\%; the authors presented these results as early evidence of a capability rather than as a method. Subsequent studies showed that a language model can rewrite its own weights~\cite{Fan2026SelfRewrite}, that LLMs can write small models from scratch and that their edits help weak pretrained checkpoints but change strong ones little~\cite{Ok2026WSPTransformers}, that written looped Transformers can solve long algorithmic tasks~\cite{Elsayed2026LoopedWSP}, and that development gains under a budget of 50 evaluations do not always carry over to held-out tests~\cite{Hu2026ExploringWSP}. An LLM given the complete weights of small image classifiers, without tools, made accurate statements mainly from local calculations and memorised knowledge of familiar datasets~\cite{Ahmed2026WeightReading}, which suggests that an agent's reading of the weights should be checked against measured performance rather than trusted.

The concept has since been applied to vision networks. Small image classifiers for medical imaging were written without training data, although they did not match trained networks~\cite{Lindholz2026WSPMedical}. Five LLMs edited convolutional and transformer classifiers to relabel classes or correct errors, more successfully when the networks had been trained to be editable~\cite{Ropinski2026EditReady}. An LLM given the weights of a small image classifier as text raised its 4-bit accuracy from 60.4\% to 77.95\%, still 2.8 percentage points below adaptive rounding~\cite{Urban2026LLMQuant}. An agent adapted a vision-language model to new domains with a few labelled images by writing input transforms, encoder edits and classifier fits~\cite{Zhao2026AgenticEdit}, and weight programs written by a language model made image classifiers, including a small vision transformer, more robust to noise and contrast changes~\cite{Li2026WeightCode}. Repair has been studied in two settings. A coding agent restored faults planted in small vision-language models, but largely only while the faults left a low-bit precision trace in the weights~\cite{Aluguvelly2026VLMRepair}. Li et al.~\cite{Li2026BlindRepair} used a Claude Opus~5.5 agent to diagnose and undo deployment faults in two classifiers, a segmentation network and an object detector. A repair script written after the agent runs, with knowledge of the fault types, repaired 30 of 48 faulted segmentation and detection models, against 33 for the agent. Not every result was positive: LLM-guided edits of an object detector showed no advantage over a random-policy control~\cite{Salem2026YOLOEdit}.

These studies show that LLMs can edit vision networks, but each addresses one kind of problem, mostly on classifiers and standard computer-vision benchmarks. To the authors' knowledge, no study has yet used an LLM agent to maintain trained segmentation networks across several of the problems they meet in service, including compression, or applied LLM weight editing to civil infrastructure. In civil infrastructure, LLMs have so far adjusted the parameters of an expert-designed pipeline~\cite{Tao2027R4Tun} rather than the weights of a trained network. The closest study on weight editing~\cite{Li2026BlindRepair} addressed repair alone, on networks trained on standard benchmarks; the present study adds quantisation, compression, adaptation and improvement on eleven infrastructure, disaster and land-cover datasets, and compares the agent with training-free techniques and with a search given the same evaluation budget.

\subsection{Research significance}

\noindent An infrastructure owner may need to restore a segmentation network whose weights have been damaged, adapt it to new imaging conditions or compress it to run on a device with less memory. In each case, the original training data and the expertise needed to retrain the network may be unavailable on site. Before relying on a network edited by an LLM agent, an engineer needs to be able to trace the changes and verify their effect on images the agent has never seen. This study therefore addresses the following research question: \textit{How effectively can an LLM agent maintain trained segmentation networks by editing their weights without retraining, and how does it compare with existing training-free methods?}

\lum{In this study, training-free refers to the absence of gradient-based optimisation of the network parameters and of retraining on the original training data.} The framework still modifies the network guided by its score on a small set of labelled validation images, which is a form of evaluation-guided, gradient-free optimisation~\cite{Rios2013DFO}; it should therefore not be read as optimisation-free, and the evaluation-matched random search of Section~\ref{sec:search} is included to test whether the agent's gains come from more than this optimisation.

\section{The Weights2Fix framework}\label{sec:design}

\begin{figure}[!t]
\centering
\includegraphics[width=\textwidth]{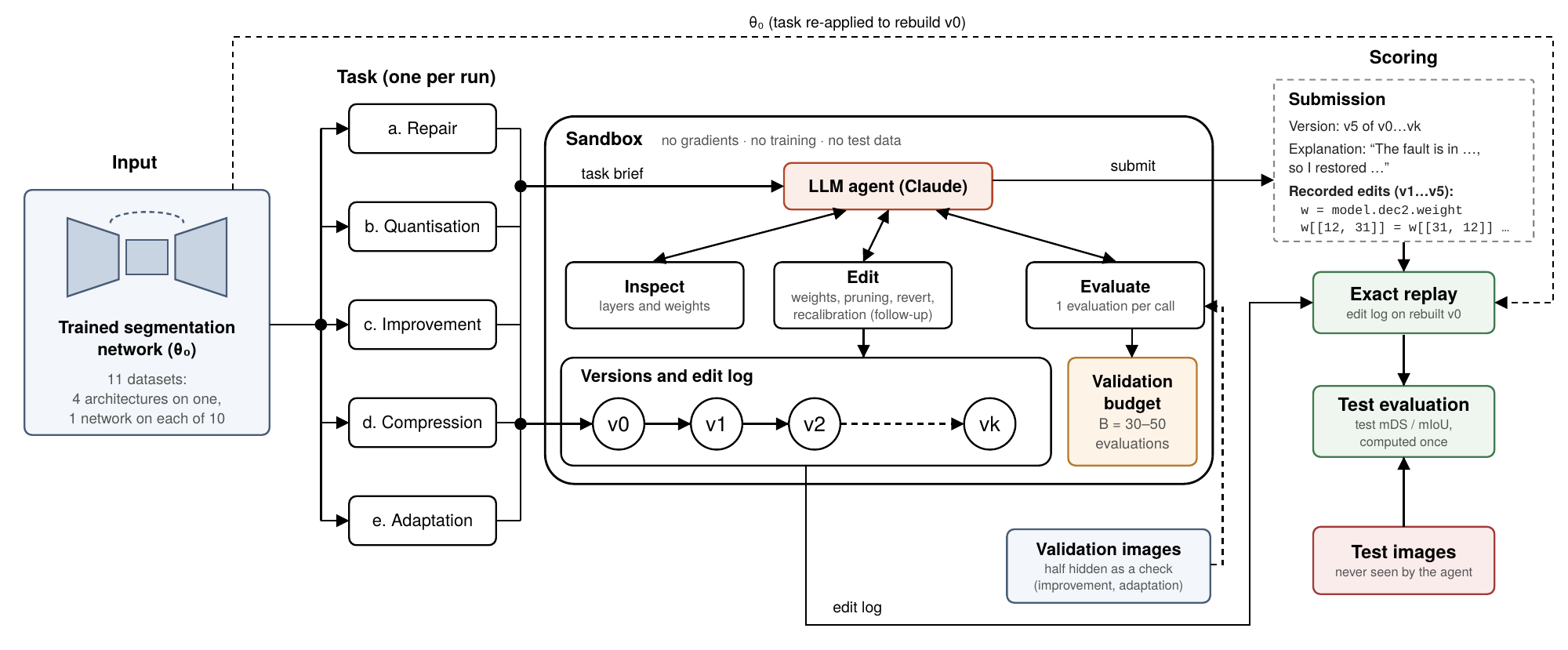}
\caption{Weights2Fix framework. Each run applies one of five tasks (a--e) to a trained network ($\theta_0$). The agent edits the weights in a sandbox under a fixed evaluation budget $B$; the submitted version is rebuilt from the edit log and scored once on unseen test images. The submission card is a schematic example.}
\label{fig:framework}
\end{figure}

\noindent Figure~\ref{fig:framework} shows how Weights2Fix maintains a trained segmentation network. For each task, the LLM agent works in a sandbox, a controlled software environment that limits the tools it can use and records every edit. The agent inspects the network, edits its weights and evaluates candidate changes on validation images within a fixed evaluation budget. The submitted network is reconstructed by replaying its edit log and scored once on test images the agent has never seen.

\subsection{The agent}

\noindent In this study, Claude Opus 5.5 (Anthropic; API model claude-opus-5-5)~\cite{Anthropic2026Opus55} was selected as the core agent because it is built for long-running agentic coding~\cite{Anthropic2026Opus55Docs}, which is the work each run requires: inspecting a network, writing and executing code, and evaluating the result over many turns. The same model was used in the closest related study~\cite{Li2026BlindRepair}. Only this LLM was tested (Section~\ref{sec:limitations}). The instructions describe the agent as an expert working directly on the weights of a trained network, state that it cannot train the network because gradients, optimisers and training mode are blocked, and ask it to proceed as an engineer diagnosing a machine: form a hypothesis from the evidence, test it with an edit and keep the edit only if it helps. At the start of a run, the agent receives a short written description of the task (summarised in Table~\ref{tab:taskdesc}), the input and output format of the network, the metric and, for multi-class networks, the class names, together with the source code of the architecture, the validation performance of the network before and after the problem and its evaluation budget. It is not told the cause of the problem, for example which fault was planted in the repair task, and it has no access to the test images; the network is run only on validation images, except for the recalibration tool of the follow-up experiment (Section~\ref{sec:adapt}), which reads unlabelled training images of the new condition. The model was accessed through the Anthropic API in November 2026, with adaptive extended thinking, the default sampling temperature and up to 16,000 output tokens per response; each run was capped at 2 million processed tokens (4 million for compression). The complete instructions, including the tool definitions, are given in \ref{app:instructions}.

\begin{table}[!t]
\centering
\small
\caption{Task descriptions given to the agent (summarised; terms in angle brackets are replaced by the values of each case).}
\label{tab:taskdesc}
\begin{tabularx}{\textwidth}{>{\raggedright\arraybackslash}p{0.2\textwidth}>{\raggedright\arraybackslash}X}
\toprule
Task & Description given to the agent \\
\midrule
Repair & The network was delivered with \ph{healthy mDS} validation mDS; its stored weights have since been damaged and it now scores \ph{start mDS}. Find what is wrong in the weights and repair it; the original weights are not available.\rule[-7pt]{0pt}{7pt} \\
Quantisation & The network will run with \ph{b}-bit weights, quantised per tensor, symmetrically and by rounding to the nearest value (the rule is stated); after this it scores \ph{start mDS}. Edit the full-precision weights so that the quantised network performs as close to full precision as possible; all evaluations report the quantised network.\rule[-7pt]{0pt}{7pt} \\
Improvement (general) & The network is healthy and fully trained (\ph{start mDS} validation mDS). Improve its validation mDS by editing its weights; retraining is not available. \\
Improvement (targeted) & As above, but in up to three rounds: identify one recurring failure with the error profile, state which layers cause it and why, edit only those layers and keep the edit only if it helps; name each failure, layer and effect in the submission.\rule[-7pt]{0pt}{7pt} \\
Compression & Make the network smaller and faster for an edge device: at most \ph{target} GFLOPs (now \ph{start mDS}), with the smallest possible loss of validation mDS; a submission that misses the target counts as a failure.\rule[-7pt]{0pt}{7pt} \\
Adaptation & The network was trained on \ph{source images} (\ph{healthy mDS} mDS there) and is now deployed on \ph{new condition}, where it scores \ph{start mDS}. Improve its mDS on the new images; evaluations use labelled images of the new condition. \\
\bottomrule
\end{tabularx}
\end{table}

The agent works in turns, as in tool-using LLM agents generally~\cite{Yao2023ReAct}: in each turn it reasons about the evidence so far, calls one or more tools and receives their results. It interacts with the network only through the tools in Table~\ref{tab:1}, which fall into four groups. Inspection tools (list\_layers, layer\_detail and read\_weights) report the weights and their statistics and are free, so that the agent can diagnose a problem before acting on it. The editing tool (run\_edit) executes Python code that changes the weights in place, and the pruning tools remove whole channels for the compression task. Evaluation tools (activation\_stats, evaluate, view\_predictions and error\_profile) run the network on validation images and each consumes one evaluation from a fixed budget. This mirrors maintenance in practice: an engineer can examine a model at no cost, but every check against labelled field images takes time and data, so evaluations are the scarce resource. Finally, every edit that changes the weights creates a new version of the network, and the agent may return to any earlier version (revert) and must submit one version with a written explanation of what it found and changed (submit). A run is organised in sessions of up to 30 turns; after each session, the agent is reminded of its current version, the evaluations used and its best validation score so far, and the run ends when the agent submits, its evaluation budget is exhausted or a cap on processed tokens is reached.

\begin{table}[!t]
\centering
\small
\caption{Tools available to the agent.}
\label{tab:1}
\noindent\rule{\textwidth}{\heavyrulewidth}\par\nobreak\nointerlineskip
\begin{tabularx}{\textwidth}{>{\raggedright\arraybackslash}p{0.30\textwidth}>{\raggedright\arraybackslash}X>{\raggedright\arraybackslash}p{0.12\textwidth}}
Tool & Function & Uses an evaluation \\
\midrule
list\_layers & All layers with parameter shapes and summary statistics\rule[-7pt]{0pt}{7pt} & No \\
layer\_detail & Per-channel norms, normalisation statistics and values of one layer\rule[-7pt]{0pt}{7pt} & No \\
read\_weights & Raw values of one tensor (up to 1024)\rule[-7pt]{0pt}{7pt} & No \\
activation\_stats & Output statistics of every layer on a few validation images\rule[-7pt]{0pt}{7pt} & Yes \\
run\_edit & Python code that inspects or changes the network in place, without gradients\rule[-7pt]{0pt}{7pt} & No \\
prune\_channels, prune\_ratio & Removal of convolution output channels, with dependent layers adjusted (compression only)\rule[-7pt]{0pt}{7pt} & No \\
evaluate & Validation mDS and related metrics of the current version\rule[-7pt]{0pt}{7pt} & Yes \\
view\_predictions & Prediction overlays on the worst or a spread of validation images\rule[-7pt]{0pt}{7pt} & Yes \\
error\_profile & Where the current version fails on the validation images (improvement and adaptation only)\rule[-7pt]{0pt}{7pt} & Yes \\
recalibrate\_normalisation$^{a}$ & Re-estimation of the normalisation statistics of all or selected layers on unlabelled images of the new condition, without gradients\rule[-7pt]{0pt}{7pt} & Yes \\
revert & Return to an earlier version\rule[-7pt]{0pt}{7pt} & No \\
submit & Submit one version as the final answer, with an explanation & No \\
\bottomrule
\end{tabularx}
\par\smallskip\footnotesize{$^{a}$ Available only in the adaptation follow-up of Section~\ref{sec:adapt}.}
\end{table}

\subsection{Sandbox and audit}

\noindent To ensure that the agent edits weights rather than retraining the network by other means, the code it writes is executed in a sandbox in which only standard numerical libraries are available (PyTorch tensor operations, NumPy and the Python math module) and gradient computation, optimisers, training mode, file and network access are disabled. The network cannot be run on arbitrary inputs outside the evaluation tools; this restriction was introduced after a pilot run in which the agent passed synthetic images through the network to test its edits without spending evaluations. Storing hidden values on library modules is also refused. Before execution, the agent's code is checked statically: imports other than PyTorch, NumPy and math are refused, as are names and attributes that give file, system or gradient access (e.g.\ \texttt{open}, \texttt{exec}, \texttt{backward}, \texttt{grad}, \texttt{optim}, \texttt{train}). The code then runs without gradients and under a time limit, and hooks on every layer stop any attempt to run the network on an input.

Every edit is recorded either as the code that the agent executed or as a structured operation, such as the removal of named channels or the loading of recalibrated normalisation statistics, and replayed on a fresh copy of the starting network, which is rebuilt from the original weights by re-applying the task (e.g.\ the planted fault or the quantisation); the submitted model is the one rebuilt from these records, not the in-memory state of the session. If the agent does not submit before its budget or turn limit is reached, the best evaluated version is submitted automatically. The test set is never visible to the agent and is used once, after submission. Such records matter because the outputs of autonomous LLM agents cannot be taken at face value: analyses of AI-scientist systems have found conclusions unsupported by the experiments actually executed, and checkpointed, reproducible records have been proposed so that each claim can be traced and verified~\cite{Queen2026DiscoveryAgent}. In Weights2Fix, the agent's explanation is therefore treated only as a description, and the result is judged by the replayed network and its test score.

\subsection{Tasks}

\noindent All tasks can be stated in the same form. Starting from the network $\theta_0$ given for the task, the agent creates versions $\theta_1, \dots, \theta_k$ by editing and seeks
\begin{equation}\label{eq:objective}
\hat{\theta} = \arg\max_{\theta \in \{\theta_0, \theta_1, \dots, \theta_k\}} \mathrm{mDS}_{\mathrm{val}}\big(q(\theta)\big),
\end{equation}
\noindent where the validation mDS (Section~\ref{sec:metrics}) can be measured at most $B$ times, the evaluation budget, $q$ is the quantisation of Eq.~(\ref{eq:quant}) in the quantisation task and the identity otherwise, and in the compression task every version must also meet the cost target. Equation~(\ref{eq:objective}) states the goal; the agent chooses which version to submit, and if it does not submit, the version with the best validation score is submitted automatically. The submitted version $\hat{\theta}$ is scored once on the test set.

Five tasks were defined, each representing a situation in which a deployed network loses or lacks accuracy:

\begin{enumerate}
  \item \textbf{Repair.} A single fault, unknown to the agent, is planted in one layer of a healthy network. The agent must restore the original performance. Repair is the only task with a known correct answer, the healthy network, and therefore tests directly whether the agent can diagnose a problem. It stands for weights damaged by memory errors, faulty conversion or tampering~\cite{Li2017ErrorPropagation,Rakin2019BFA}, although the planted faults are simpler than such damage (Section~\ref{sec:limitations}).
  \item \textbf{Quantisation.} All convolution and linear weights are stored at \textit{b} bits using symmetric per-tensor round-to-nearest quantisation,
  \begin{equation}\label{eq:quant}
  q(w) = s\,\mathrm{clip}\!\left(\mathrm{round}\!\left(\frac{w}{s}\right), -Q, Q\right), \qquad s = \frac{\max|W|}{Q}, \qquad Q = 2^{b-1}-1,
  \end{equation}
  \noindent where $W$ is a convolution or linear weight tensor and $w$ one of its values; biases and normalisation layers are kept in full precision. The agent edits the full-precision weights so that the quantised network performs as well as possible.
  \item \textbf{Improvement.} The agent attempts to improve a healthy, fully trained network, either in general or by targeting its most frequent errors.
  \item \textbf{Compression.} The agent must reduce the computational cost of the network to a target (in GFLOPs and parameters) while retaining as much accuracy as possible.
  \item \textbf{Adaptation.} The network is used on images that differ from its training data, either through a change in imaging conditions or a different dataset. The agent edits the weights using labelled images of the new condition.
\end{enumerate}

\subsection{Metrics for model assessment}\label{sec:metrics}

\noindent Following Asadi Shamsabadi et al.~\cite{AsadiShamsabadi2022ViT}, the performance of each network was measured by the mean Dice score (mDS)~\cite{Dice1945} over all images, expressed as a percentage:

\begin{equation}
\mathrm{mDS} = \frac{100}{N} \sum_{i=1}^{N} \frac{2\,|P_i \cap G_i|}{|P_i| + |G_i|}
\end{equation}
\noindent where $N$ is the number of images, and $P_i$ and $G_i$ are the predicted and ground-truth foreground pixels of image $i$, with the sigmoid output thresholded at 0.5. For the networks with one output channel per class (Section~\ref{sec:datasets}), the Dice score of each image is averaged over the classes present in its label or its prediction, and pixels without a label are ignored; the mean intersection over union (mIoU) over classes~\cite{Everingham2010VOC} is also given in Supplementary Table S1, which is available in the repository of this study (see Data availability). On the ten datasets of the across-domain part, binary ones included, every network has one output channel per class, background included (\ref{app:net}).  The background class is therefore part of the per-image average on these datasets, so their scores are higher than the foreground-only Dice used on CRACK500 and the two parts should not be compared directly; tiles without labelled pixels count as 1. On CRACK500, an image in which neither the label nor the prediction contains any foreground counts as 1, and one with foreground predicted but none labelled as 0. A damaged network was considered restored when its test mDS was no more than 1 mDS below that of the healthy network, and restored exactly when the two differed by less than 0.05 mDS. Computational cost was measured in GFLOPs and parameters  at the input size of each dataset (448 $\times$ 448 pixels on CRACK500 and 768 $\times$ 768 on the ten datasets), by counting the operations of a forward pass, and the cost of the agent in US dollars from the number of tokens processed.

\section{Experimental setup}\label{sec:setup}

\subsection{Datasets}\label{sec:datasets}

\noindent The study covered eleven public datasets (Table~\ref{tab:10}): seven from infrastructure inspection and construction and four from disaster damage and land cover, which extend the tests to aerial and satellite scenes. The datasets were used in two complementary parts. In the \textit{across-domain} part, one network of the same architecture was trained on each of ten datasets, two binary (DeepCrack and Bijie) and eight multi-class, with up to 19 classes, to test whether the agent's behaviour holds across domains and numbers of classes. In the \textit{across-architecture} part, four compact networks of different architectures, and a fifth, larger network used only for compression, were trained on one dataset, CRACK500~\cite{Yang2020FPHBN}, to test whether it holds across architectures; this part also used three fault seeds per network in repair and two independent agent runs in improvement and adaptation.

For the across-domain part, official splits were kept where available (RescueNet, FloodNet, S2DS and HBD). For DeepCrack, Corrosion and LoveDA, 15\% of the official training set was held out for validation, and for LoveDA, whose test labels are not public, the official validation set served as the test set. CDW and Bijie, which have no official split, were split 75/15/10 at random with a fixed seed, and RailSem19 by frame number, so that neighbouring video frames fall in the same split. Images were resized with their aspect ratio kept and cut into 768 $\times$ 768 tiles; small images were resized whole. Splits were made per image before tiling, so that no image contributes tiles to more than one split. For the across-architecture part, CRACK500 was used with its standard training, validation and test split (1,896 / 348 / 1,124 image crops, cut from 250 / 50 / 200 photographs), with images resized to 448 $\times$ 448 pixels; in its adaptation task, the DeepCrack dataset~\cite{Liu2019DeepCrack} served as an unseen domain, with its 300 training images as the labelled adaptation set and its 237 test images for the final assessment. In both parts, the agent and the baselines chose their edits using only validation images (for the DeepCrack adaptation of the CRACK500 networks, the labelled adaptation set), except that normalisation recalibration and the recalibration tool also use unlabelled training images (Table~\ref{tab:3}); the test images were scored once, after submission.

\begin{table}[!t]
\centering
\small
\caption{The eleven datasets. Across-domain part: one network per dataset (first two groups; images cut into tiles after splitting). Across-architecture part: four compact networks and a larger one for compression on CRACK500 (last row).}
\label{tab:10}
\renewcommand{\arraystretch}{1.15}
\begin{tabularx}{\textwidth}{@{}>{\raggedright\arraybackslash}p{0.25\textwidth}>{\raggedright\arraybackslash}X>{\centering\arraybackslash}p{0.13\textwidth}>{\centering\arraybackslash}p{0.22\textwidth}@{}}
\toprule
Dataset & Domain & Classes (incl. background) & Images (train / val / test) \\
\midrule
\multicolumn{4}{@{}l}{\textit{Infrastructure inspection and construction}} \\
DeepCrack~\cite{Liu2019DeepCrack} & Pavement and concrete cracks & 2 & 255 / 45 / 237 \\
S2DS~\cite{Benz2022S2DS} & Concrete structural defects & 7 & 563 / 87 / 93 \\
Corrosion condition states~\cite{Bianchi2021CorrosionData} & Steel bridge corrosion & 4 & 337 / 59 / 44 \\
HBD~\cite{Wong2024HBD} & Building components & 12 & 2,679 / 350 / 349 \\
CDW~\cite{Sirimewan2025CDW} & Construction and demolition waste & 11 & 322 / 65 / 43 \\
RailSem19~\cite{Zendel2019RailSem19} & Railway scenes & 19 & 6,375 / 1,275 / 850 \\
\multicolumn{4}{@{}l}{\textit{Disaster damage and land cover}} \\
RescueNet~\cite{Rahnemoonfar2023RescueNet} & Hurricane damage (drone) & 11 & 3,595 / 449 / 450 \\
FloodNet~\cite{Rahnemoonfar2021FloodNet} & Flood damage (drone) & 10 & 1,445 / 450 / 448 \\
Bijie~\cite{Ji2020Landslides} & Landslides (satellite) & 2 & 2,080 / 416 / 277 \\
LoveDA~\cite{Wang2021LoveDA} & Land use and land cover (satellite) & 7 & 2,144 / 378 / 1,669 \\
\midrule
\multicolumn{4}{@{}l}{\textit{Across-architecture part}} \\
CRACK500~\cite{Yang2020FPHBN} & Pavement cracks & 2 & 1,896 / 348 / 1,124 \\
\bottomrule
\end{tabularx}
\end{table}

\subsection{Networks}

\noindent All network architectures were designed and trained for the CRACK500 task by LLM agents from a design brief, i.e.\ a written specification of the task and of the size and computation limits of the target edge device (at most 5 M parameters and 8 GFLOPs), in a separate, unpublished study by the authors. The brief was drafted by an LLM that interviewed an inspection engineer. Within a search, either a single agent or a fixed team of five agents with separate roles (literature reviewer, planner, model designer, trainer and evaluator) proposed, trained and evaluated candidate architectures within the same budget (at most 30 training runs and 24 GPU hours) and submitted the best; ``search 2'' to ``search 5'' in Table~\ref{tab:2} denote independent repetitions of this process with identical settings. m1 and m2 are compact encoder--decoder networks with strip-pooling context, m3 follows ERFNet with factorised one-dimensional convolutions, all three with group normalisation, and m4 uses MobileNetV3-style inverted-residual blocks with squeeze-and-excitation, batch normalisation and drop-path. c1 came from a search with the same task but no size limit.

The nine candidate networks for compression (Section~\ref{sec:compression}) were the networks submitted in these searches that exceeded the edge-device limit. Four compact networks (m1--m4) with different architectures and sizes were used for all tasks in the across-architecture part, and one larger network (c1) was added for compression to an edge-device limit (Table~\ref{tab:2}). The CRACK500 networks were trained from scratch with the same protocol (Dice loss, Adam, learning rate 5 $\times$ 10$^{-5}$, 80 epochs). For the across-domain part, one base network with the architecture of m4 was trained on each dataset, with only its output layer changed to the number of classes and the same training recipe. The two binary datasets (DeepCrack and Bijie) used the CRACK500 budget of about 76,000 training steps; the multi-class networks had not converged under this budget (e.g. on CDW the validation mIoU rose from 19.4 to 30.2 when training was extended), so their training was extended to three times the number of steps.

\begin{table}[!t]
\centering
\small
\caption{Networks used in this study.}
\label{tab:2}
\renewcommand{\arraystretch}{1.15}
\begin{tabularx}{\textwidth}{@{}>{\raggedright\arraybackslash}p{0.09\textwidth}>{\raggedright\arraybackslash}X>{\centering\arraybackslash}p{0.15\textwidth}>{\centering\arraybackslash}p{0.15\textwidth}>{\centering\arraybackslash}p{0.13\textwidth}@{}}
\toprule
Network & Origin & Parameters (M) & Validation mDS & Test mDS \\
\midrule
m1 & Single agent, search 2 & 0.16 & 74.96 & 68.02 \\
m2 & Single agent, search 4 & 0.18 & 75.64 & 68.81 \\
m3 & Agent team, search 5 & 0.27 & 75.57 & 68.54 \\
m4 & Single agent, search 3 & 1.87 & 74.51 & 67.07 \\
c1 & Agent team, no size limit & 13.87 & 77.23 & 70.65 \\
\bottomrule
\end{tabularx}
\end{table}

\subsection{Faults planted for the repair task}

\noindent Eight fault types were planted in a randomly selected layer: weights scaled by 50 (scale\_layer) or by 3 (scale\_small), weights set to zero (zero\_layer), weights negated (sign\_flip), output channels permuted (channel\_swap), Gaussian noise of 0.5 times the weight standard deviation (noise), a shifted output bias (output\_bias) and corrupted normalisation statistics (bn\_stats). On the ten datasets, each fault was planted once per dataset (seed 0); the output-bias fault raises the bias of the class the network predicts most, so that the damaged network predicts that class almost everywhere, and the output layer is never the target of the layer faults. A case was skipped when the damage lowered the validation mDS by less than 1, which left 70 of the 80 cases.

On the CRACK500 networks, each fault was planted with three random seeds per network. Of the 96 possible cases (8 faults $\times$ 3 seeds $\times$ 4 networks), 17 were not planted: the output bias was planted with one seed per network rather than three (8 cases), and the normalisation statistics fault requires batch normalisation, which only m4 contains (9 cases). Two further $\times$50 faults were dropped because a second seed chose the same layer as an earlier one, giving an identical case, and 16 because they did not lower the validation mDS (10 Gaussian noise, 2 weights $\times$50, and one each of weights $\times$3, zeroed layer, channel permutation and normalisation statistics), leaving 61 cases. The two parts therefore used different exclusion rules: on CRACK500, a case was skipped only if the fault did not lower the validation mDS at all, and on the ten datasets if it lowered it by less than 1 mDS.

\subsection{Image conditions for the adaptation task}

\noindent Three deployment conditions were simulated with a deterministic random seed per image: drone imaging (down-sampling to one third of the resolution, motion blur with a 9-pixel kernel at a random angle, and JPEG compression at quality 40), poor lighting (darkening with a gamma of 1.8 and a factor of 0.45, Gaussian sensor noise and JPEG compression at quality 70), and a phone camera (sensor noise, defocus blur and strong JPEG compression). All three were applied in the across-domain part, as their effect on each network was not known in advance. On CRACK500, the phone-camera condition reduced the mDS of the networks by only 1.1--2.6, which left too little room for improvement, so the across-architecture part used the drone and poor-lighting conditions and the change of dataset to DeepCrack.

\subsection{Baselines}\label{sec:baselines}

\noindent Each task was compared with established rule-based techniques that require no LLM (Table~\ref{tab:3}). They were chosen because, like the agent, they require no training. Most use less information than the agent, which also receives labelled validation images and up to 50 evaluations; the evaluation-matched random search described below controls for this difference. Normalisation recalibration and the bias correction of the DFQ-style baseline also use unlabelled training images. Methods that learn the rounding on calibration data, such as AdaRound~\cite{Nagel2020AdaRound}, or that fine-tune the network after pruning~\cite{Li2017PruningFilters,Wei2025Pruning}, fall outside this setting. For quantisation on the CRACK500 networks, two further baselines were added: per-channel round-to-nearest, which uses a finer quantisation format, and a variant of data-free quantisation (DFQ)~\cite{Nagel2019DFQ}. This DFQ-style baseline equalises the output channels of each convolution followed by batch normalisation and the input channels of the next convolution in convolution--normalisation--ReLU--convolution chains, with the normalisation layers absorbing the rescaling so that the full-precision output is unchanged; it then corrects the bias that quantisation introduces, using the mean input of each layer on 64 unlabelled training images instead of the analytical estimate of the original method, and quantises the weights per tensor as in Eq.~(\ref{eq:quant}). 

As the equalisation used here requires batch normalisation, only the bias correction applies to the group-normalised m1 and m2. On m4, equalisation was applied to all 78 convolutions followed by batch normalisation and to 6 convolution--normalisation--ReLU--convolution chains, and changed the full-precision output by at most 0.2\%. To test whether the agent's gains come from more than the evaluations it uses, a random search with the same evaluation budget was also run (Section~\ref{sec:search}). Normalisation recalibration replaces the running statistics of every batch-normalisation layer $l$ with averages over $M$ batches of unlabelled images of the new condition,
\begin{equation}\label{eq:recal}
\mu_l = \frac{1}{M}\sum_{m=1}^{M} \bar{x}_{l,m}, \qquad \sigma_l^2 = \frac{1}{M}\sum_{m=1}^{M} s^2_{l,m},
\end{equation}
\noindent where $\bar{x}_{l,m}$ and $s^2_{l,m}$ are the per-channel mean and variance of the input to layer $l$ in batch $m$ ($M = 25$ batches of eight images, i.e.\ 200 images). All baselines are deterministic except normalisation recalibration: the statistics are re-estimated with the network in training mode, so random layer skipping (stochastic depth) in some of the networks makes repeated recalibrations differ slightly. Recomputing it under poor lighting for nine of the ten networks of the across-domain part (all but S2DS) changed the test mDS by a median of 0.2 mDS and at most 1.1 mDS, in both directions, which would change one of these comparisons (the agent without the tool on FloodNet under poor lighting, from worse than recalibration to similar) and none for the agent with the tool; the scores reported are those of the original runs.

\begin{table}[!t]
\centering
\small
\caption{Baselines for each task.}
\label{tab:3}
\renewcommand{\arraystretch}{1.15}
\begin{tabularx}{\textwidth}{@{}>{\raggedright\arraybackslash}p{0.21\textwidth}>{\raggedright\arraybackslash}p{0.27\textwidth}>{\raggedright\arraybackslash}X@{}}
\toprule
Task & Baseline & Description \\
\midrule
Repair & Normalisation outlier reset & Rescales the layer whose weight magnitude deviates most from similar layers \\
Repair & Normalisation recalibration & Re-estimates normalisation statistics on training images \\
Quantisation & Round-to-nearest & Quantisation without correction \\
Quantisation & MSE clipping & Per-layer clipping range that minimises the quantisation error \\
Quantisation & Per-channel round-to-nearest & One quantisation scale per output channel instead of per tensor (CRACK500 networks only) \\
Quantisation & DFQ-style & Channel equalisation through batch normalisation and across layers, bias correction on 64 unlabelled training images, then per-tensor quantisation~\cite{Nagel2019DFQ} (CRACK500 networks only) \\
Improvement, adaptation & Threshold tuning & Decision threshold chosen on the search images \\
Improvement, adaptation (multi-class networks) & Logit-bias tuning & One additive offset per class on the output logits, chosen by coordinate search on the search images and written into the output layer's bias; with two classes it is equivalent to threshold tuning \\
Adaptation & Normalisation recalibration & Normalisation statistics re-estimated on images of the new condition \\
Compression & Magnitude pruning & Removes the channels with the smallest L1 norm until the target is met; with and without recalibration \\
\bottomrule
\end{tabularx}
\end{table}

\subsection{Implementation}\label{sec:impl}

\noindent In the across-domain part, the cases for each dataset were the eight fault types, 4- and 3-bit quantisation, general and targeted improvement, compression to half the GFLOPs, and adaptation to the three image conditions, giving 16 agent cases per dataset. For the multi-class networks, threshold tuning is replaced by logit-bias tuning (Table~\ref{tab:3}), and the error profile reports per-class recall, precision and IoU, the most frequent confusions between classes, false alarms of absent classes and missed classes. The agent was given a fixed budget of validation evaluations per task: 50 for repair, quantisation, improvement and adaptation, and 30 for compression. These budgets were set as upper limits rather than targets: they leave room for several rounds of diagnosis and correction while limiting the cost of a run and the risk of over-fitting to the validation images. The agent never used the full budget; in the across-domain part, it used about 11 evaluations on average in the main runs (Table~\ref{tab:11}) and at most 47. In two submissions, the agent reverted to an earlier version and then submitted a version number that no longer existed, which the sandbox replaced with the latest remaining version; the sandbox was corrected to refuse such submissions, both cases were rerun, and an automated check of all submission explanations found no other case. For improvement and adaptation, the agent evaluated on half of the validation images, and the other half was kept as a hidden check against over-fitting; in the across-domain part, up to 100 evenly spaced validation tiles were used (all 45 and 87 tiles for DeepCrack and S2DS), so that in improvement and adaptation the agent searched on at most 50 and the remainder formed the check, and every method was scored once on the whole test split.

On the ten datasets, one agent run was performed for each case. The agent ran on an internet-connected node of the NCI Gadi supercomputer, and its evaluations were scored on a separate NVIDIA V100 GPU node or, when that node was unavailable, on the agent's CPU; scores are identical up to floating-point rounding. On the CRACK500 networks, two independent agent runs were performed for each case in the quantisation, improvement and adaptation tasks, and the mean of the two runs is reported. All computations, including the final test scoring, were performed on CPUs of the NCI Gadi supercomputer, with two threads per agent run, as the agent does not require a GPU.

As the hardware affects only the wall-clock time, agent efficiency is reported as evaluations used and API cost. The framework was implemented in Python 3.11.7 with PyTorch 2.14 and NumPy 2.4; CPU computations ran on Intel Xeon Cascade Lake processors and GPU computations on NVIDIA V100 GPUs.

\section{Results and discussion}\label{sec:results}

\begin{figure}[H]
\centering
\includegraphics[width=\textwidth]{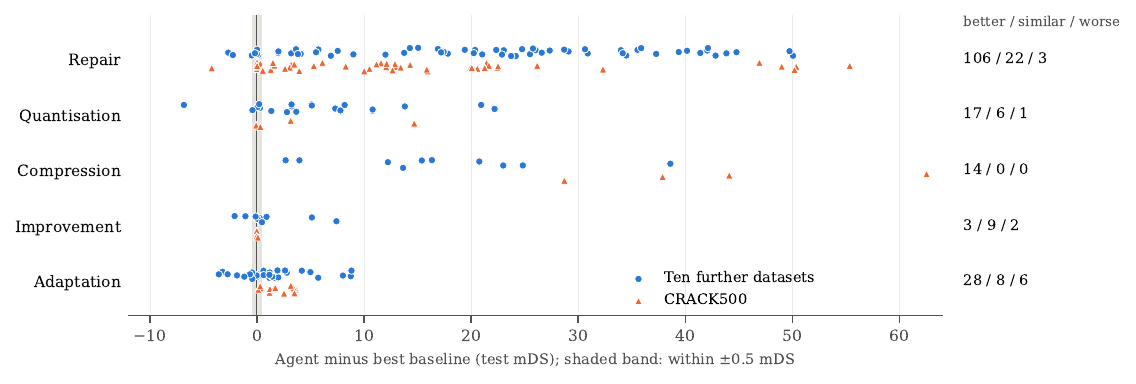}
\caption{Agent minus best baseline (test mDS) in 225 cases on the eleven datasets; targeted improvement is not shown. Best baseline: the better rule-based technique for each case, chosen with hindsight (CRACK500 quantisation: round-to-nearest and MSE clipping). Adaptation uses the agent with the recalibration tool on the ten datasets and without it on CRACK500. Shaded band: within $\pm$0.5 mDS. Right: cases better / similar / worse.}
\label{fig:overview}
\end{figure}

\noindent Fig.~\ref{fig:overview} compares the agent with the better rule-based technique in each case of repair, quantisation, compression, general improvement and adaptation on the eleven datasets, and Table~\ref{tab:11} summarises the across-domain part. The agent was better in most cases of repair, quantisation and compression. In adaptation, it matched the better baseline on its own and was better in most cases when given normalisation recalibration as a tool. In improvement, the weakest task, it was better than the baselines on three of the ten datasets and similar or worse on the others. The tasks are discussed below in this order, combining both parts, followed by the comparison with a random search, the cost of the agent and the limitations of the study (Section~\ref{sec:limitations}). Comparing binary and multi-class networks in the across-domain part, the margin of the agent over the baselines was larger on the multi-class networks in repair (median 19.4 against 9.0 mDS) and quantisation (6.2 against 0.8 mDS), where the damage was also larger, whereas the two binary networks were above 90 mDS before any change, which left little room in improvement. Examples of the predictions before and after each task, selected as described in \ref{app:examples}, are shown in Fig.~\ref{fig:qual_lowlight} and in \ref{app:examples}.

\begin{table}[H]
\centering
\small
\caption{Summary of the across-domain part, ten datasets (test mDS). Changes are relative to the starting network; the best baseline is the better rule-based technique for each case, chosen with hindsight; similar = within 0.5 mDS.}
\label{tab:11}
\setlength{\tabcolsep}{4pt}
\begin{tabular}{@{}>{\raggedright\arraybackslash}p{3.7cm} c r r c r r@{}}
\toprule
 & & \multicolumn{2}{c}{Median change} & Agent vs best & Mean & Mean cost \\
\cmidrule(lr){3-4}
Task & Cases & Agent & Best baseline & baseline (B/S/W)$^{c}$ & evaluations & (US\$) \\
\midrule
Repair & 70 & +22.4 & 0.0 & 54/14/2 & 4.0 & 0.70 \\
Quantisation & 20 & +8.9 & +4.6 & 15/4/1 & 9.3 & 1.64 \\
Improvement (general) & 10 & +1.8 & +2.2 & 3/5/2 & 20.4 & 0.63 \\
Improvement (targeted) & 10 & +1.3 & +2.2 & 0/3/7 & 11.5 & 0.46 \\
Logit-bias tuning + agent$^{a}$ & 10 & +0.3 & -- & 4/6/0 & 19.2 & 0.89 \\
Compression & 10 & $-$12.7 & $-$28.5 & 10/0/0 & 23.0 & 2.83 \\
Adaptation & 30 & +4.6 & +4.6 & 11/8/11 & 20.1 & 1.18 \\
Adaptation + recalibration tool$^{b}$ & 30 & +5.2 & +4.6 & 19/5/6 & 26.9 & 1.70 \\
\bottomrule
\end{tabular}
\par\smallskip\footnotesize{$^{a}$ Follow-up: the agent starts from the network improved by logit-bias tuning; its change and comparison are relative to that network. $^{b}$ Follow-up: the agent is also given normalisation recalibration as a tool. $^{c}$ Number of cases in which the agent was better (B), similar (S) or worse (W).}
\end{table}

\subsection{Repair of damaged networks}\label{sec:repair}

\noindent Across both parts, the agent restored 96 of the 131 damaged networks (73\%) to within 1 mDS of the healthy network, compared with 18 (14\%) for the normalisation outlier reset. On the ten datasets, it restored 56 of the 70 damaged networks (80\%; 57\% exactly), compared with 14\% for the outlier reset (Table~\ref{tab:11}; per-dataset results in Table~\ref{tab:supp}), and every case of scaled weights, flipped signs, a shifted output bias and corrupted normalisation statistics was restored, mostly within one to four evaluations. Swapped channels (5 of 10 restored) and zeroed layers (2 of 10) remained the hardest, but even in these cases the agent recovered a median of 94\% and 89\% of the lost mDS, respectively. The only other case not restored was Gaussian noise on Bijie (86.45 against 92.29 mDS). Unlike on CRACK500, every sign flip was restored. All ten networks share the architecture of m4, which uses batch normalisation, and on CRACK500 the agent likewise restored all three sign flips on m4 but only three of nine on the group-normalised m1--m3; the stored statistics of a batch-normalisation layer no longer match the negated weights of the preceding layer, which probably reveals the fault. A baseline was better in only two cases, both with corrupted normalisation statistics (FloodNet and S2DS), where normalisation recalibration, designed for this fault, exceeded even the healthy network.

On the CRACK500 networks, the agent restored 66\% of the damaged networks (40 of 61 cases) and 52\% exactly, whereas the outlier reset restored 13\% (Table~\ref{tab:4}). The agent ended above the outlier reset in 53 cases and below it in one (a sign flip on m2, 45.80 against 50.03 mDS), and it never ended below the starting network. As expected, the rule-based technique was effective only for the fault it was designed for: it restored seven of the eight layers scaled by 50, but almost no other fault. In contrast, the agent restored all faults that leave a visible trace in the weight statistics (scaled weights, a shifted output bias and corrupted normalisation statistics), typically within one or two evaluations and at a cost below US\$0.40 per case. As Li et al.~\cite{Li2026BlindRepair} showed for deployment faults, a script written for a known fault type can match an agent. The outlier reset used here is a general rule, not such a script, and no comparable script exists for the other four tasks.

\begin{table}[!htbp]
\centering
\small
\caption{Repair results on the test set (restored = within 1 mDS of the healthy network).}
\label{tab:4}
\renewcommand{\arraystretch}{1.2}
\begin{tabularx}{\textwidth}{@{}>{\raggedright\arraybackslash}p{0.24\textwidth}*{7}{>{\centering\arraybackslash}X}@{}}
\toprule
 & & \multicolumn{5}{c}{Agent} & Outlier reset \\
\cmidrule(lr){3-7}\cmidrule(l){8-8}
Fault & Cases & Restored & Exact & Layer named & Mean evals & Cost (US\$) & Restored \\
\midrule
Weights $\times$50 & 8 & 100\% & 100\% & 100\% & 1.0 & 1.35 & 88\% \\
Weights $\times$3 & 11 & 100\% & 100\% & 100\% & 1.0 & 1.85 & 9\% \\
Output bias & 4 & 100\% & 100\% & 100\% & 2.2 & 0.90 & 0\% \\
Normalisation statistics* & 2 & 100\% & 100\% & 100\% & 2.5 & 0.74 & 0\% \\
Gaussian noise & 2 & 50\% & 0\% & 0\% & 15.0 & 3.42 & 0\% \\
Layer set to zero & 11 & 55\% & 9\% & 91\% & 17.1 & 8.47 & 0\% \\
Sign flip & 12 & 50\% & 42\% & 42\% & 12.3 & 14.18 & 0\% \\
Channel permutation & 11 & 18\% & 9\% & 9\% & 14.4 & 16.54 & 0\% \\
\textbf{All} & \textbf{61} & \textbf{66\%} & \textbf{52\%} & \textbf{67\%} & \textbf{9.1} & \textbf{47.45} & \textbf{13\%} \\
\bottomrule
\end{tabularx}
\par\smallskip\footnotesize{* Normalisation recalibration also restored both cases, but not exactly. Mean evals: validation evaluations per case; cost: total over all cases of each fault.}
\end{table}

Faults that preserve the weight statistics were considerably harder. A permutation of output channels leaves every per-layer statistic unchanged, and the agent identified the affected layer in only 9\% of these cases. Conversely, a layer set to zero was located in 91\% of cases but restored in only 55\%, as the original values cannot be inferred once they are erased; in these cases, the agent typically compensated through the neighbouring layers. Even when the full performance was not restored, the agent improved the mean validation mDS from 42.10 to 69.51 for sign flips and from 41.80 to 71.76 for zeroed layers. The position of the fault had little influence: the agent restored 60\%, 71\% and 71\% of faults in early, middle and late layers, respectively (18 of 30, 10 of 14 and 12 of 17 cases), which suggests that the type of damage, rather than its location, determines the difficulty of the repair.

\subsection{Quantisation}

\noindent On the ten datasets, the agent outperformed MSE clipping in 15 of the 20 cases (median difference +4.4 mDS), and the margin was largest at 3 bits on the multi-class networks, e.g. 37.60 against 16.67 mDS on RailSem19 and 56.33 against 34.15 mDS on S2DS. At 3 bits, the median agent network was 9.2 mDS below the healthy network, compared with 20.6 mDS for MSE clipping. The only failure was 3-bit FloodNet, where the agent found no version better than the quantised network and submitted it unchanged, whereas MSE clipping gained 6.8 mDS.

On the CRACK500 networks, round-to-nearest quantisation at 3 bits reduced the mDS of m1 and m4 by 10.1 and 47.2, respectively (Table~\ref{tab:5}). The agent recovered most of this loss, achieving 67.66 mDS on m1 (healthy: 68.02) and 58.15 on m4. It also exceeded the two further baselines: the DFQ-style baseline reached 61.79 and 54.74 mDS, and per-channel round-to-nearest, despite its finer format, 61.44 and 33.55 mDS. On m2, which was only slightly affected by quantisation, all methods were within 1.2 mDS of each other (67.45--68.62). At 4 bits, m4 lost only 0.70 mDS, all methods ended within 0.4 mDS (66.23--66.63), and the agent recovered little of the loss (66.54 against 66.37), although its validation mDS rose by about 2. With so little room for improvement, part of the validation gain reflected the validation images rather than a better network, which the single test evaluation exposes. Cases in which round-to-nearest quantisation reduced the validation mDS by less than 1 were not run, as no correction was required; this excluded m3 at both bit widths and m1 and m2 at 4 bits, so Table~\ref{tab:5} lists four cases.

\begin{table}[!t]
\centering
\small
\caption{Quantisation results (test mDS). Best value in bold.}
\label{tab:5}
\setlength{\tabcolsep}{3pt}
\begin{tabularx}{\textwidth}{>{\raggedright\arraybackslash}p{0.09\textwidth}>{\raggedright\arraybackslash}p{0.05\textwidth}*{6}{>{\raggedright\arraybackslash}X}}
\toprule
Network & Bits & Full precision & Round to nearest & Per-channel$^{a}$ & DFQ-style$^{b}$ & MSE clipping & Agent \\
\midrule
m1 & 3 & 68.02 & 57.94 & 61.44 & 61.79 & 64.52 & \textbf{67.66} \\
m2 & 3 & 68.81 & 67.75 & 68.48 & 67.45 & \textbf{68.62} & 68.53 \\
m4 & 3 & 67.07 & 19.88 & 33.55 & 54.74 & 43.47 & \textbf{58.15} \\
m4 & 4 & 67.07 & 66.37 & \textbf{66.63} & 66.55 & 66.23 & 66.54 \\
\bottomrule
\end{tabularx}
\par\smallskip\footnotesize{$^{a}$ Per-channel round-to-nearest uses one scale per output channel, a finer quantisation format than the per-tensor format that the other methods, including the agent, had to keep. $^{b}$ Only the bias correction applies to m1 and m2, which use group normalisation (Section~\ref{sec:baselines}).}
\end{table}

In contrast to the repair task, there is no original state to restore in quantisation. The agent therefore had to reshape the full-precision weights so that they remain accurate after rounding. For example, on m1 at 3 bits, the agent first noticed that the network uses group normalisation, whose output does not change when all weights of one group of channels are multiplied by the same positive factor. It exploited this invariance to give each group its own quantisation step within the single per-tensor scale, by choosing the best step for each group and then rescaling the groups to share one step, which on its own raised the validation mDS from 62.54 to about 72.7. It then replaced round-to-nearest with its own rounding rule, in which each weight was rounded up or down so as to preserve the sum of each kernel and output channel, since the inputs after the ReLU activations are positive and spatially smooth. Together, these edits recovered almost the entire loss (74.73 against 74.96 mDS at full precision), and a second, independent run arrived at the same two ideas and a similar score (74.82 mDS). These strategies resemble established techniques, namely weight equalisation between layers~\cite{Nagel2019DFQ} and adaptive rounding~\cite{Nagel2020AdaRound}, and a similar balancing of rounding errors within each kernel was found by an LLM quantising a small image classifier~\cite{Urban2026LLMQuant}; here, the agent derived them from the structure of the specific network and applied them without training data or gradients. The agent thus rediscovered known techniques and adapted them to the network at hand, which may explain why it exceeded the DFQ-style baseline where the loss was large; where the loss was small, the established techniques were as good.

\subsection{Compression}\label{sec:compression}

\noindent On the ten datasets, all ten networks met the target of half the GFLOPs, and the agent retained more accuracy than both pruning baselines in every case. It lost a median of 12.7 mDS, against 28.5 mDS for the better pruning baseline, and on DeepCrack it retained 96\% of the healthy mDS, whereas pruning retained 54\%. The losses were nevertheless substantial on some multi-class networks (16.9 mDS on RailSem19 and 26.3 mDS on S2DS), indicating that halving the computation without retraining remains costly for these networks.

On the CRACK500 networks, both the agent and magnitude pruning met every computational target (Table~\ref{tab:7}). However, magnitude pruning reduced every network to below 5 mDS on the test images, i.e. it produced networks that detect almost nothing, while the agent retained between 33.4 and 62.5 mDS. On m4, the agent halved the computation at a cost of 4.6 mDS (from 67.07 to 62.52). Recalibrating the normalisation statistics after pruning did not change the results of the group-normalised networks, which store no running statistics. Magnitude pruning without fine-tuning is a weak reference, so these results show mainly that the agent can choose what to remove; they do not show that compression without retraining is competitive with pruning followed by fine-tuning~\cite{Li2017PruningFilters,Wei2025Pruning}.

\begin{table}[!htbp]
\centering
\small
\caption{Compression results (test mDS).}
\label{tab:7}
\renewcommand{\arraystretch}{1.15}
\begin{tabularx}{\textwidth}{@{}>{\raggedright\arraybackslash}p{0.09\textwidth}>{\raggedright\arraybackslash}X>{\centering\arraybackslash}p{0.13\textwidth}>{\centering\arraybackslash}p{0.13\textwidth}>{\centering\arraybackslash}p{0.16\textwidth}@{}}
\toprule
Network & Target & Original & Agent & Magnitude pruning \\
\midrule
c1 & $\leq$ 8 GFLOPs and $\leq$ 5 M parameters & 70.65 & \textbf{33.37} & 4.67 \\
m1 & Half the GFLOPs & 68.02 & \textbf{41.28} & 3.41 \\
m2 & Half the GFLOPs & 68.81 & \textbf{47.11} & 3.01 \\
m4 & Half the GFLOPs & 67.07 & \textbf{62.52} & 0.00 \\
\bottomrule
\end{tabularx}
\end{table}

The submission explanations show how the agent chose what to remove. On m4, it first noted that the weight norms and normalisation scales were almost identical across channels, so that weight-based importance scores gave little signal, and relied instead on the structure of the network: since the network had been trained with drop-path, which randomly skips residual blocks at rates that rise with depth, it switched off six late residual blocks by setting the scale of their output normalisation layer to zero, so that each block added only a constant close to its average output. Each of these blocks was then pruned to a single hidden channel with the pruning tool, which removed its computation from the GFLOPs counted on a forward pass. It kept only the blocks whose removal it had verified by evaluation, rejecting a further step that reduced the validation mDS to 56.55. It then pruned 25--50\% of the expansion channels of the remaining blocks and compensated for the average contribution of the removed channels in the following normalisation layer, reaching 0.741 GFLOPs (target 0.761) with a validation mDS of 70.75, against 74.51 before compression. On c1, reaching about one seventh of the original GFLOPs required cutting the full- and half-resolution layers that delineate fine outlines, as each resolution level cost about the same computation. The agent also removed the three deepest resolution levels, which hold most of the parameters but little of the computation, so the network ended at 7.89 GFLOPs (limit 8) but only 0.11 M parameters (limit 5 M). The agent itself reported that this loss of accuracy was large and could not be avoided without retraining; the compressed c1 (33.37 mDS) was in fact less accurate than the uncompressed m4 (67.07 mDS), which needs only about 1.5 GFLOPs, so for a sevenfold reduction, choosing a smaller network remains the better option. Moreover, five of the nine candidate networks could not be pruned with the dependency-aware pruning library~\cite{Fang2023DepGraph}, neither by the baseline nor by the agent, because of attention blocks or custom reshaping operations; this limits which networks can be compressed rather than biasing the comparison.

\subsection{Adaptation to new imaging conditions}\label{sec:adapt}

\noindent On the ten datasets, the agent improved 27 of the 30 networks by more than 0.5 mDS (median +4.6 mDS) and never reduced a network by more than 0.5 mDS, whereas normalisation recalibration reduced five networks and logit-bias tuning two. Neither baseline was consistently better than the other: recalibration was strongest under poor lighting and logit-bias tuning under the phone condition. The agent outperformed recalibration in 19 cases and logit-bias tuning in 18, and on average matched the better of the two chosen with hindsight for each case (11 cases better, 8 similar and 11 worse). Its largest margin over both baselines without the tool was on HBD phone images (+7.6 mDS).

On the CRACK500 networks, the mean of the two agent runs improved the test mDS in all 12 network--condition pairs (Table~\ref{tab:8}), by a median of 2.5 mDS (range 0.1--34.8), and matched or exceeded both rule-based techniques in every case. The largest gains were obtained on the DeepCrack dataset, where the agent improved every network by 2.3--9.0 mDS and exceeded the best rule-based technique by 1.7--3.6 mDS. Threshold tuning changed the networks by at most 0.9 mDS. Normalisation recalibration, applicable only to m4 because the other networks use group normalisation, improved it by 5.5 mDS on DeepCrack but slightly reduced it under the drone condition.

\begin{table}[!htbp]
\centering
\small
\caption{Adaptation results (test mDS). Agent = mean of two independent runs, with the individual runs in brackets.}
\label{tab:8}
\setlength{\tabcolsep}{4pt}
\begin{tabular}{@{}l l r l r r r@{}}
\toprule
 & & & & Agent + & Normalisation & Threshold \\
Network & Condition & Before & Agent & tool$^{a}$ & recalibration & tuning \\
\midrule
m1 & DeepCrack & 73.69 & \textbf{78.22} (78.02, 78.42) & -- & -- & 74.62 \\
m1 & Drone & 65.59 & \textbf{67.16} (67.20, 67.11) & -- & -- & 66.00 \\
m1 & Poor lighting & 58.12 & \textbf{62.02} (62.56, 61.48) & -- & -- & 58.60 \\
m2 & DeepCrack & 75.18 & \textbf{77.50} (77.85, 77.14) & -- & -- & 75.85 \\
m2 & Drone & 67.30 & \textbf{67.68} (67.62, 67.74) & -- & -- & 67.32 \\
m2 & Poor lighting & 61.81 & \textbf{65.03} (65.68, 64.38) & -- & -- & 61.88 \\
m3 & DeepCrack & 72.91 & \textbf{75.62} (75.42, 75.81) & -- & -- & 73.10 \\
m3 & Drone & 62.57 & \textbf{63.84} (63.26, 64.42) & -- & -- & 62.64 \\
m3 & Poor lighting & 62.61 & \textbf{62.73} (62.86, 62.60) & -- & -- & 62.63 \\
m4 & DeepCrack & 68.11 & \textbf{77.07} (78.11, 76.02) & 76.32 & 73.58 & 68.59 \\
m4 & Drone & 63.89 & \textbf{65.57} (65.67, 65.46) & 65.16 & 63.76 & 63.87 \\
m4 & Poor lighting & 28.20 & \textbf{63.04} (62.92, 63.15) & 61.90 & 62.75 & 28.11 \\
\bottomrule
\end{tabular}
\par\smallskip\footnotesize $^{a}$ Follow-up run (one run) in which the agent was also given normalisation recalibration as a tool (Section~\ref{sec:adapt}). -- Not applicable: m1--m3 use group normalisation, which stores no running statistics.
\end{table}

Poor lighting affected m4 most severely (28.20 mDS), as its batch-normalisation statistics no longer matched the darkened images. For m1--m3, which use group normalisation, normalisation recalibration and the recalibration tool do not apply, as these layers store no running statistics; their scores under poor lighting remained much higher (58.12 to 62.61 mDS), as group normalisation already computes the statistics of each image. The agent and normalisation recalibration both recovered m4 to about 63 mDS (63.04 and 62.75), but by different routes: instead of re-estimating the normalisation statistics, in both runs the agent folded a brightness and contrast correction into the weights and bias of the first convolution (one run also added a light smoothing filter), so that the darkened images reached the rest of the network much as images taken in normal light would. Under the drone condition, the gains were smaller (0.4--1.7 mDS), as down-sampling and blur remove fine detail that editing the network cannot restore. The two independent runs differed by 0.7 mDS on average and by at most 2.1 mDS.

On DeepCrack, the agent found from the error profile that m4 over-predicted the foreground (precision 49\% against recall 81\%) and that shifting the output bias alone barely helped, which it attributed to a change in the input images rather than a misplaced threshold. It therefore switched about 75 of the 78 batch-normalisation layers to normalise each input with its own statistics instead of the stored CRACK500 averages, a technique known as prediction-time batch normalisation~\cite{Schneider2020CovariateShift,Nado2020PredictionTimeBN}, and lowered the output bias. The agent itself noted that this makes the output depend on the images processed together. All methods were scored in the same batches of eight images, so these statistics were computed over eight images at a time. Because a deployed network often processes one image at a time, all 24 agent adaptation runs on the CRACK500 networks were re-scored with one test image at a time: this run rose from 78.11 to 78.65 mDS, and the scores of the other 23 runs, which did not use batch statistics, were unchanged. None of the 60 agent adaptation runs on the ten datasets, with or without the recalibration tool, used batch statistics.

\begin{figure}[!htbp]
\centering
\includegraphics[width=\textwidth]{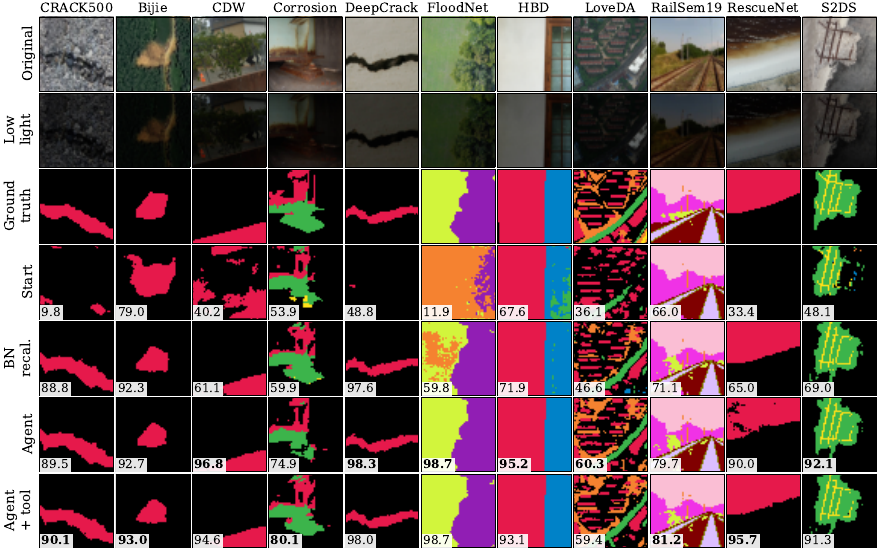}
\caption[Examples of adaptation to poor lighting]{Examples of adaptation to poor lighting on all eleven datasets (CRACK500: network m4), selected as described in \ref{app:examples}. Second row: darkened input. Black: first class, usually background. Numbers: Dice score of the image, best of each column in bold. The recalibration panels were recomputed and may differ slightly from the reported scores (Section~\ref{sec:baselines}). S2DS images are reproduced with permission of the authors~\cite{Benz2022S2DS}.}
\label{fig:qual_lowlight}
\end{figure}

In a follow-up experiment, the agent was given normalisation recalibration as an additional tool (Table~\ref{tab:1}), which it could apply to all or selected layers and combine with its own edits; the tool uses unlabelled images of the new condition and no gradients, so the setting remains free of training. Across the 30 across-domain cases, the agent with the tool was the best of the four methods in 19 cases, compared with 4 for the agent without it, 5 for logit-bias tuning and 2 for recalibration, and it outperformed the better baseline chosen with hindsight in 19 cases, was similar in 5 and worse in 6, against 11, 8 and 11 without the tool. Compared directly with the agent without the tool, it was better in 17 cases, similar in 9 and worse in 4, and it raised the median gain from 4.6 to 5.2 mDS. The tool helped most under poor lighting, where it was the best method in 8 of the 10 datasets and never worse than the better baseline. The largest gain was on FloodNet under poor lighting, from 9.88 to 53.26 mDS, against 48.28 mDS for recalibration and 47.03 mDS for the agent without the tool. The agent also used the tool selectively: on HBD phone images, where recalibration alone reduced the network to 37.56 mDS, the agent combined it with its own edits and reached 47.60 mDS. Fig.~\ref{fig:qual_lowlight} shows selected examples under poor lighting: on FloodNet, for example, the starting network labelled almost the whole darkened image as flooded road and water, whereas the agent with the tool recovered the grass and part of the trees. On individual images, however, the best method varied.

However, the agent then tended to use the tool even where it did not help. Under the drone condition on Corrosion and S2DS, where recalibration alone reduced the networks by 1.7 and 5.0 mDS, the agent applied it and finished 0.35 and 1.78 mDS below the starting network, whereas without the tool it had gained 0.2 and 3.2 mDS; on CDW phone images, it relied on the tool and reached 21.74 mDS, against 26.41 mDS without it. In total, the agent with the tool finished below the starting network in 4 of the 30 cases, by up to 1.8 mDS, whereas without the tool no network fell by more than 0.5 mDS. The tool also increased the effort per case, from 20.1 to 26.9 evaluations and from US\$1.18 to US\$1.70 on average. On CRACK500, the tool did not help: m4 reached 76.32, 65.16 and 61.90 mDS on DeepCrack, the drone condition and poor lighting, slightly below the mean of the two runs without the tool in all three conditions and below recalibration alone under poor lighting (Table~\ref{tab:8}). Giving the agent an established technique as a tool therefore improved its adaptation in most cases, consistent with Takehi et al.~\cite{Takehi2026WeightSpace}, whose agent identified which of two language models had been fine-tuned to be sycophantic only once it could inspect their attention patterns; however, the agent did not always check whether the tool suited the case. A simple safeguard is to compare the result with and without the tool before submitting. Simulated with the existing runs, by keeping for each case whichever of the two agent runs scored higher on the held-out half of the validation images, this safeguard corrected two of the three cases above and raised the median gain from 5.2 to 5.5 mDS; however, the held-out images picked the run that was better on the test set in only 18 of the 30 cases, so the check needs more held-out images than were used here.

\begin{figure}[!htbp]
\centering
\includegraphics[width=\textwidth]{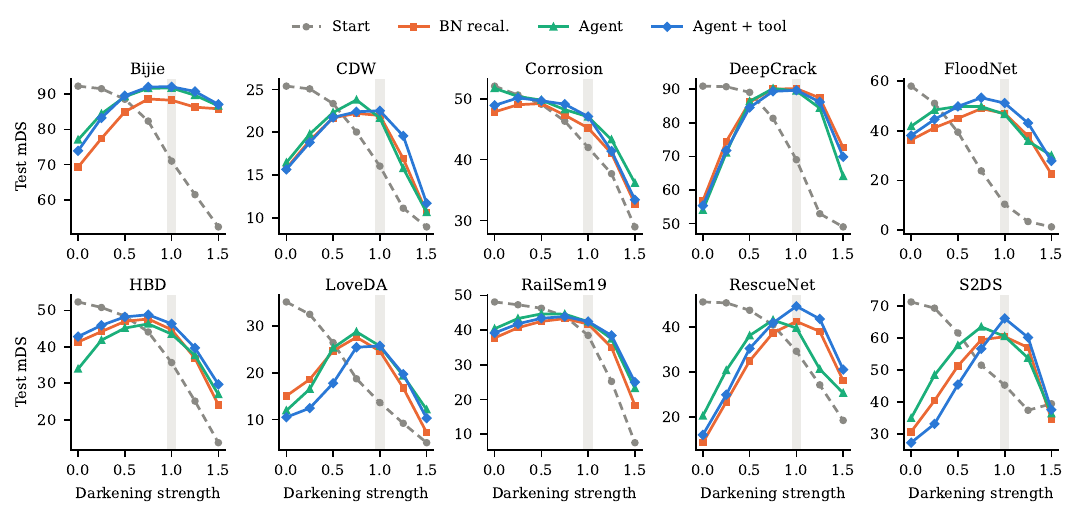}
\caption{Test mDS of the poor-lighting networks on images darkened at strengths from 0 (original) to 1.5. Shaded band: strength 1, the condition adapted to. Start: unadapted network. Up to 400 test images per dataset.}
\label{fig:strength}
\end{figure}

To test whether the adaptations transfer to other strengths of the same condition, the poor-lighting networks were evaluated on 400 test images per dataset darkened at seven strengths, from 0 (the original images) to 1.5, where 1 reproduces the condition used in the experiments exactly (Fig.~\ref{fig:strength}). All adapted networks transferred to darker images than those they were adapted to: at strengths 1.25 and 1.5, they remained above the unadapted network on all ten and nine datasets, respectively, and the agent with the recalibration tool was the best method on 8 of 10 datasets at strength 1.25, with a median gain of 14.6 mDS over the unadapted network against 11.8 for recalibration. In contrast, none of the adaptations transferred back to normal lighting: on the original images, every adapted network scored below the unadapted one, by a median of 17 to 21 mDS depending on the method (e.g. 57.9 against 38.1 mDS on FloodNet for the agent with the tool), and the adapted networks became better than the unadapted one only from a strength of 0.5 to 1. Adaptation by editing the weights, like recalibration, therefore specialises a network to the condition it was adapted for, so in practice the adapted network should be kept alongside the original and selected only when the condition is detected.

\subsection{Improvement of healthy networks}

\noindent On the ten datasets, general improvement raised the healthy networks by a median of 1.8 mDS, with large gains on CDW (25.40 to 36.93 mDS) and RescueNet (44.60 to 54.54 mDS), where the agent also exceeded logit-bias tuning by 7.4 and 5.1 mDS. Across the ten datasets, however, the agent was better than logit-bias tuning on three, similar on five and worse on two, and targeted improvement, which directed the agent to the weakest classes, was lower than general improvement on six datasets and higher on one. On S2DS, a validation gain of 2.7 mDS was not confirmed on the check half (+0.2 mDS). In a follow-up experiment, the agent started from the network already improved by logit-bias tuning, so that only its additional gain was credited to it. It raised the test mDS further on four datasets, by up to 6.5 mDS (CDW, from 29.52 to 36.04 mDS), changed it by less than 0.5 mDS on the other six and never reduced it by more than 0.1 mDS, and the combination was the best of the three methods on five datasets, e.g. 75.85 mDS on S2DS against 73.88 mDS for logit-bias tuning and 73.74 mDS for the agent alone. On RescueNet, however, the agent added nothing to the tuned network, whereas starting from the healthy network it had reached 54.54 mDS, so the two routes complement each other.

On the CRACK500 networks, the improvement was marginal (Table~\ref{tab:6}). On average, the agent improved the test mDS by 0.09 in the general task and 0.06 in the targeted task, similar to threshold tuning (0.06). Gains were small but consistent on m1 and m4 (up to +0.30 in a single run), and both independent runs improved these networks; on m2 and m3, no method changed the mDS by more than 0.07.

\begin{table}[!t]
\centering
\small
\caption{Change in test mDS when improving healthy networks (mean of two agent runs).}
\label{tab:6}
\renewcommand{\arraystretch}{1.15}
\begin{tabularx}{\textwidth}{@{}>{\raggedright\arraybackslash}p{0.12\textwidth}>{\centering\arraybackslash}X>{\centering\arraybackslash}X>{\centering\arraybackslash}X>{\centering\arraybackslash}X@{}}
\toprule
Network & Healthy test mDS & Agent, general & Agent, targeted & Threshold tuning \\
\midrule
m1 & 68.02 & +0.21 & +0.17 & +0.09 \\
m2 & 68.81 & $-$0.01 & 0.00 & +0.02 \\
m3 & 68.54 & $-$0.05 & 0.00 & 0.00 \\
m4 & 67.07 & +0.22 & +0.08 & +0.14 \\
Mean &  & +0.09 & +0.06 & +0.06 \\
\bottomrule
\end{tabularx}
\end{table}
Across both parts, the weaker networks gained most and the strong CRACK500 networks little. This is expected, as training had already brought the weights of the strong networks close to an optimum for the training distribution, which leaves little room for improvement without new information. It agrees with the observation that editing weights can remove an obstacle that hides an ability but cannot add an ability the network lacks~\cite{Takehi2026WeightSpace}, and with the gains on weak but not strong pretrained checkpoints reported by Ok and Lee~\cite{Ok2026WSPTransformers}.

\subsection{Comparison with an evaluation-matched search}\label{sec:search}

\noindent Most rule-based baselines use no validation evaluations (threshold and logit-bias tuning use the labelled search images), whereas the agent was allowed up to 50. To test whether the agent's gains come from more than the evaluations themselves, every case except compression, in both parts, was repeated with a random search that received the same budget of 50 evaluations on the same validation images and started from the same network. At each step, the search selected a random weight tensor, applied one random change (scaling by a log-normal factor, clipping to the mean $\pm k$ standard deviations or adding a small shift) and kept the change only if the validation mDS increased; it used no knowledge of the fault, the task or the network. Compression was not included, as random weight changes cannot remove computation. A comparable control was used by Salem~\cite{Salem2026YOLOEdit}, who found no advantage of LLM-guided edits of an object detector over a random policy.

\begin{table}[!t]
\centering
\small
\caption{Agent compared with a random search given the same budget of 50 validation evaluations (test mDS; similar = within $\pm$0.5 mDS). Ten-dataset adaptation uses the agent without the recalibration tool; with it, the agent was better in 25, similar in 4 and worse in 1 of the 30 cases.}
\label{tab:search}
\renewcommand{\arraystretch}{1.15}
\begin{tabular}{lcccc}
\toprule
 & & Agent vs search & \multicolumn{2}{c}{Median change from start} \\
\cmidrule(lr){4-5}
Task & Cases & (better/similar/worse) & Search & Agent \\
\midrule
\multicolumn{5}{l}{\textit{Across-architecture part (CRACK500)}} \\
Repair & 61 & 47 / 6 / 8 & +1.1 & +6.1 \\
Quantisation & 4 & 3 / 1 / 0 & +2.0 & +5.3 \\
Improvement (general) & 4 & 0 / 4 / 0 & +0.05 & +0.10 \\
Improvement (targeted) & 4 & 0 / 4 / 0 & +0.05 & +0.04 \\
Adaptation & 12 & 10 / 2 / 0 & +0.5 & +2.5 \\
Subtotal & 85 & 60 / 17 / 8 & & \\
\midrule
\multicolumn{5}{l}{\textit{Across-domain part (ten datasets)}} \\
Repair & 70 & 64 / 4 / 2 & +0.8 & +22.4 \\
Quantisation & 20 & 19 / 1 / 0 & +1.1 & +8.9 \\
Improvement (general) & 10 & 6 / 4 / 0 & +0.1 & +1.8 \\
Improvement (targeted) & 10 & 4 / 6 / 0 & +0.1 & +1.3 \\
Adaptation & 30 & 28 / 2 / 0 & +0.9 & +4.6 \\
Subtotal & 140 & 121 / 17 / 2 & & \\
\midrule
\textbf{All} & \textbf{225} & \textbf{181 / 34 / 10} & & \\
\bottomrule
\end{tabular}
\end{table}

Across the 225 cases, the agent achieved a higher test mDS than the random search in 181, a similar one in 34 and a lower one in 10 (Table~\ref{tab:search}). In the across-domain part (140 cases), it was better in 121, similar in 17 and worse in 2. In repair, the search restored 5 of the 70 damaged networks, against 56 for the agent, and in quantisation and adaptation it gained a median of 1.1 and 0.9 mDS, against 8.9 and 4.6 for the agent. The agent also gained more than the search when improving the healthy networks (a median of 1.8 and 1.3 mDS for general and targeted improvement, against 0.1), although these gains remained small. Because the search kept every change that raised the validation mDS, it finished more than 0.5 mDS below the starting network in 15 of the 140 cases, by up to 1.9 mDS, as changes that helped on the search images did not carry over to the test images; the agent did so in none. The search was better in only two cases, both with corrupted normalisation statistics, where it exceeded even the healthy network; the agent had restored the healthy network within five and one evaluations, whereas the search used all 50.

In the across-architecture part (85 cases), the agent was better in 60, similar in 17 and worse in 8. The difference was largest in repair, where the search restored 8 of the 61 damaged networks, against 40 for the agent; in quantisation and adaptation, it gained a median of 2.0 and 0.5 mDS, against 5.3 and 2.5 for the agent, and in improvement both changed the networks by less than 0.2 mDS. The eight cases in which the search was better were all sign flips, channel permutations or Gaussian noise, the faults that the agent could rarely locate on CRACK500 (Section~\ref{sec:repair}); for example, on m2 with a sign flip, the search reached 58.97 mDS against 56.16 for the agent. In these cases, the agent submitted after 8 to 23 evaluations, whereas the search always used all 50. Where the agent cannot form a correct hypothesis, a blind search with the remaining budget can therefore still find partial improvements, which suggests combining the two, e.g. by letting the agent hand the remaining evaluations to a search when its own hypotheses are exhausted.

The agent's advantage therefore does not come from the evaluations alone. The random search was, however, the simplest possible search; a stronger gradient-free search with the same budget, such as evolution strategies~\cite{Salimans2017ES}, may narrow the gap.

\subsection{Cost of the agent}

\noindent The agent required no GPU: in the across-architecture part, all experiments were performed on CPU, and in the across-domain part, GPUs were used to score the agent's evaluations, the random search and the final tests, but the agent itself needs none (Section~\ref{sec:impl}). The main runs on the ten datasets cost US\$156 in total, with a mean of US\$0.70 per repair, US\$1.64 per quantisation, US\$0.55 per improvement, US\$2.83 per compression and US\$1.18 per adaptation case; the follow-up experiments cost about US\$60 more (Table~\ref{tab:11}). On CRACK500, the agent cost approximately US\$108 across the five tasks (Table~\ref{tab:9}). Faults that leave a trace in the weight statistics were repaired at a cost below US\$0.40 per case, whereas the others cost US\$0.77--1.71 per case. These costs are modest, although the agent requires a connection to the LLM and a set of labelled validation images.

\begin{table}[!t]
\centering
\small
\caption{Cost of the agent.}
\label{tab:9}
\begin{tabularx}{\textwidth}{>{\raggedright\arraybackslash}X>{\raggedright\arraybackslash}X>{\raggedright\arraybackslash}X}
\toprule
Task & Agent runs & Total cost (US\$) \\
\midrule
Repair & 61 & 47.45 \\
Quantisation & 8 & 17.91  \\
Improvement & 16 & 9.27 \\
Compression & 4 & 12.64 \\
Adaptation & 24 & 20.59 \\
\bottomrule
\end{tabularx}
\end{table}

\lum{\subsection{Implications for automated infrastructure inspection}\label{sec:implications}}

\noindent \lum{In current practice, a segmentation network used for inspection~\cite{Spencer2019Advances,Koch2015Review} is typically trained once and then used until its accuracy is questioned, at which point it is retrained or replaced by specialists, although deployed machine-learning models are known to need continuous maintenance over their service life~\cite{Sculley2015TechDebt,Paleyes2022Deploying}. The results suggest a different workflow, in which the network could be maintained in service like other inspection equipment: once one of the problems described in Section~\ref{sec:background} has been identified, an inspector labels a small set of images of the affected condition and the agent corrects the network without a training pipeline or a GPU, provided it can reach the LLM. Because every edit is logged and replayed exactly, the asset owner can review what was changed before the edited network is approved, keep it as a versioned record alongside other inspection records, and revert to the original network at any time. For the problems that editing can correct, this could make the maintenance of inspection networks a routine, auditable step of asset management rather than a retraining project, within the limitations set out below.}

\subsection{Limitations}\label{sec:limitations}

\noindent The results should be read with the following limitations. First, all results were obtained with one LLM, Claude Opus~5.5~\cite{Anthropic2026Opus55}, and may change with other models or later versions. Second, in the across-domain part, each dataset had one network, one run per case and, in repair, one fault seed, and some test sets are small (43 images for CDW and 44 for Corrosion), so differences within about 0.5 mDS are reported as similar and single cases should not be over-interpreted; the two runs on CRACK500 differed by up to 2.1 mDS. Third, the faults and imaging conditions were simulated, so that their effect could be controlled and the correct answer was known; the planted faults act on whole layers, whereas real damage such as bit flips may affect single values, and real changes of condition may be more varied. Fourth, the baselines are training-free techniques; DFQ-style and per-channel quantisation were added only for the CRACK500 networks, and methods that use calibration data or fine-tuning (e.g.\ adaptive rounding, or fine-tuning after pruning) were not included. Fifth, the agent was told which task it faced, so diagnosing the cause of an unexplained loss of accuracy remains to be tested, and in quantisation only the weights were quantised, with activations kept in full precision. Sixth, the agent needs labelled validation images of the new condition to score its edits, and in one adaptation route it relied on batch statistics, which makes the output depend on the images processed together. Finally, the recalibration tool, the start from logit-bias tuning and the safeguard simulation were added after the main runs, so they are reported as follow-up analyses rather than as part of the original protocol.

\section{Conclusions}\label{sec:conclusions}
\noindent Considering that trained segmentation networks often lose accuracy in service and that retraining is rarely feasible on site, this study proposed Weights2Fix, a framework in which an LLM agent maintains a trained network by editing its weights directly, without gradients or retraining. The agent was restricted to a sandbox with a fixed evaluation budget, every edit was replayed exactly, and the final networks were scored once on hidden test images of eleven datasets. The main conclusions are as follows:

\begin{enumerate}
\item \textbf{An LLM agent can maintain trained segmentation networks by editing their weights, without retraining.} Compared with a random search that received the same budget of evaluations, the agent achieved a higher test mDS in 181 of 225 cases across the eleven datasets and a lower one in 10, so its advantage does not come from the evaluations alone.

\item \textbf{The agent diagnosed and corrected damage, quantisation and compression losses and changes in imaging conditions, but barely improved healthy networks.} It restored 73\% of 131 damaged networks, compared with 14\% for a rule-based repair, and restored every fault that leaves a visible trace in the weight statistics. It outperformed MSE clipping in most quantisation cases, and a DFQ-style baseline on the two CRACK500 networks that lost most at 3 bits, e.g. recovering one network from 19.88 to 58.15 mDS, against 54.74 for the DFQ-style baseline. When the computation was halved, it retained more accuracy than magnitude pruning in every case, although losses remained large without retraining. In contrast, the improvement of well-trained networks was marginal and comparable to threshold or logit-bias tuning, as editing could remove an obstacle but not add an ability that the network lacked.

\item \textbf{Combining the agent with an established technique gave the best adaptation.} When normalisation recalibration was offered to the agent as a tool, it became the best adaptation method in 19 of the 30 cases on the ten datasets, against 4 for the agent alone, and on most datasets its adapted networks also remained the most accurate under images darker than those they were adapted to.

\item \textbf{The agent did not always check whether the tool suited the case, and adapted networks were specific to their condition.} In a few cases, such as S2DS images from a drone, recalibration lowered accuracy and the agent alone was better. Comparing runs with and without the tool on held-out images corrected two of three such cases, but needs more held-out images to be reliable. Moreover, every network adapted to poor lighting, by any method, lost accuracy on images taken in normal light, so the original network should be kept and the adapted one used only when the new condition is detected.
\end{enumerate}

\lum{The work presented in this paper indicates that LLM agents can serve as auditable engineers of trained vision models, supporting the lifecycle maintenance of AI-enabled infrastructure inspection systems by diagnosing and correcting problems that fixed rules do not address.} In practice, the framework could help an owner restore a network after suspected damage or adapt it when the imaging conditions change. It needs a small set of labelled images and an evaluation budget, and an agent run cost on average between about US\$0.50 and US\$3.20 in this study, depending on the task. Compression without retraining remained costly in accuracy, and the compressed and quantised networks were not yet measured on a device.

Two aspects of the present study set the direction for future work. First, the agent scored its edits on a small set of labelled validation images (at most 50 tiles of the new condition on the ten datasets in adaptation). This is far less than retraining requires~\cite{Wang2018DASurvey}, but labelled images of a new condition are rarely available on site when a deployed network starts to fail, and such failures tend to go unnoticed~\cite{Rabanser2019FailingLoudly}. Future work will therefore detect changes in imaging conditions and verify the agent's fixes without labels, as unsupervised adaptation methods do for the adaptation step~\cite{Wang2021Tent,Liang2020SHOT}, which would also decide when an adapted network should be used and whether a tool suits the case. Second, the framework should be tested with other LLMs and with transformer-based networks~\cite{Dosovitskiy2021ViT,Liu2021CrackFormer}, which store information differently. Its compressed networks should be measured on edge devices~\cite{Wang2026LiteCrackNAS} and its quantisation compared with methods that learn the rounding from calibration data~\cite{Nagel2020AdaRound}. Finally, combining the agent with a search and with lightweight reference information may address faults that leave no trace in the weight statistics.

\section*{Acknowledgements}
\noindent This research was undertaken with the assistance of resources and services from the National Computational Infrastructure (NCI) under project sn11, which is supported by the Australian Government. The LLM API costs were funded by the HDR Research Funding Scheme, The University of Sydney.

\section*{CRediT authorship contribution statement}
\noindent \textbf{Aisha Ajmal:} Conceptualization, Methodology, Software, Validation, Formal analysis, Investigation, Data curation, Writing -- original draft, Writing -- review \& editing, Visualization. \textbf{Elyas Asadi Shamsabadi:} Conceptualization, Methodology, Software, Validation, Formal analysis, Investigation, Resources, Writing -- original draft, Writing -- review \& editing, Visualization, Supervision. \textbf{Luming Shen:} Conceptualization, Methodology, Validation, Formal analysis, Investigation, Writing -- review \& editing, Supervision. \textbf{Daniel Dias-da-Costa:} Conceptualization, Methodology, Validation, Formal analysis, Investigation, Resources, Writing -- review \& editing, Supervision, Project administration, Funding acquisition.

\section*{Declaration of competing interest}
\noindent The authors declare that they have no known competing financial interests or personal relationships that could have appeared to influence the work reported in this paper.

\section*{Data availability}
\noindent The datasets used in this study are publicly available from their original sources~\cite{Yang2020FPHBN,Liu2019DeepCrack,Benz2022S2DS,Bianchi2021CorrosionData,Wong2024HBD,Sirimewan2025CDW,Rahnemoonfar2023RescueNet,Rahnemoonfar2021FloodNet,Ji2020Landslides,Wang2021LoveDA,Zendel2019RailSem19}. The code, the trained networks, the agent edit logs (one folder per case, with the agent's prompts, tool calls, edits and validation scores) and the per-case results on the ten datasets of the across-domain part (Supplementary Table S1, file Supplementary\_Table\_S1.xlsx, summarised in \ref{app:supp}) are available at \url{https://github.com/aishaajmal-sydney/weights2fix}. 

\appendix
\renewcommand{\appendixname}{Appendix}
\section{Complete instructions given to the agent}\label{app:instructions}
\setcounter{figure}{0}\setcounter{table}{0}
\noindent This appendix reproduces the instructions that the LLM agent (Claude Opus 5.5) received in every run. They are taken verbatim from the source code of the framework. Text in braces, e.g.\ \texttt{\{start:.2f\}}, is a placeholder that is filled in for each case (for example the validation mDS of the starting network, the bit width or the compression target). The instructions consist of one system prompt, into which the task description (\ref{app:task}), the description of the network (\ref{app:net}), the architecture source code and the tool list are inserted, followed by short user messages that start and continue the run (\ref{app:msg}).

\subsection{System prompt}
\begin{Verbatim}[fontsize=\scriptsize,frame=single]
You are an expert in neural networks working directly in WEIGHT SPACE. You can read a
    trained
network's weights and activations and change them with Python code, but you cannot train
    it: gradients, optimisers
and training mode are blocked. Think like an engineer diagnosing a machine: form a
    hypothesis from the evidence,
test it with an edit, keep it only if it helps.

{task}

THE MODEL
{model_text}
Architecture source code:
```python
{code}
```

TOOLS AND BUDGET
- list_layers / layer_detail / read_weights: inspect weights (free).
- activation_stats: forward a few validation images and summarise every layer's output
    (costs 1 evaluation).
- run_edit(code): Python that changes `model` in place (also usable for analysis with
    print). Allowed: torch, nn,
  F, math, np. Each successful edit that changes weights creates a new version. You may
    read and change weights
  here, but you may NOT run the network or any of its layers on any input (real or
    synthetic), and you may not
  re-implement its forward computation to do so: the network is run only through the
    tools below that cost
  evaluations.
- evaluate: validation mDS, {eval_extra}precision, recall, per-image spread, params and
    GFLOPs of the current
  version (costs 1 evaluation).
- view_predictions: overlays of predictions on validation images (costs 1 evaluation).
{prune_line}{profile_line}- revert(version): go back to an earlier version (free).
    Version 0 = the model you were given.
- submit(version, explanation): your final answer. Explain what you found and changed.
You have {budget} evaluations in total. Work step by step and submit before the budget
    runs out.
\end{Verbatim}
\noindent Placeholders: \texttt{\{task\}} is replaced by the task description of \ref{app:task}; \texttt{\{model\_text\}} by the description of \ref{app:net}; \texttt{\{code\}} by the Python source code of the architecture (first 12,000 characters); \texttt{\{budget\}} by the evaluation budget (50, or 30 for compression); \texttt{\{eval\_extra\}} by ``mIoU, per-class IoU,'' for multi-class networks. \texttt{\{prune\_line\}} and \texttt{\{profile\_line\}} are replaced by the optional tool descriptions below, or removed when the tool is not available.

\needspace{13\baselineskip}
\paragraph{Compression only (\texttt{\{prune\_line\}}).}
\begin{Verbatim}[fontsize=\scriptsize,frame=single]
- prune_channels(module, channels): remove output channels of one Conv2d; our code
    adjusts every layer that
  depends on them (next convs, norms, residual partners) and reports the new size. This
    is the only way
  to change the network's structure. Free; creates a new version.
- prune_ratio(ratios): {module: fraction} - for each Conv2d, remove that fraction of its
    output channels with the
  smallest L1 weight norm (one version per layer). Free. If a removal breaks a
    constraint (e.g. GroupNorm
  groups), that call is undone and the layer is named.
\end{Verbatim}

\paragraph{Improvement and adaptation only (\texttt{\{profile\_line\}}).}
\begin{Verbatim}[fontsize=\scriptsize,frame=single]
- error_profile: where the current version fails ({profile_text}) on the validation
    images (costs 1
  evaluation).
\end{Verbatim}
\paragraph{Adaptation follow-up with the recalibration tool only (appended to \texttt{\{profile\_line\}}).}
\begin{Verbatim}[fontsize=\scriptsize,frame=single]
- recalibrate_normalisation(layers): re-estimate the running mean and variance of the
    BatchNorm layers from
  200 unlabelled training images of the new condition (all BatchNorm layers, or only the
    named ones); the
  weights are not changed. Creates a new version (costs 1 evaluation).
\end{Verbatim}
\subsection{Task descriptions}\label{app:task}
\paragraph{Repair.}
\begin{Verbatim}[fontsize=\scriptsize,frame=single]
TASK: REPAIR. This {net} was delivered with validation mDS {healthy:.2f}. Its stored
    weights have since been damaged, and it now scores {start:.2f}. Find what is wrong
    in the weights and repair it, so that it performs as delivered. You do not have the
    original weights.
\end{Verbatim}
\paragraph{Quantisation.}
\begin{Verbatim}[fontsize=\scriptsize,frame=single]
TASK: QUANTISATION REPAIR. This network ({healthy:.2f} validation mDS in full precision)
    will run on an edge device with {bits}-bit weights: EVERY Conv/Linear weight tensor
    is quantised per tensor, symmetric, round to nearest, with scale = max|W| /
    (2^({bits}-1) - 1); biases and normalisation layers stay in float. After this naive
    quantisation it scores {start:.2f}. You edit the FLOAT weights; every evaluation,
    activation_stats and view_predictions reports the QUANTISED network, and the
    quantised version of what you submit is what counts. Make the quantised network
    perform as close to full precision as possible.
\end{Verbatim}
\paragraph{Improvement (general).}
\begin{Verbatim}[fontsize=\scriptsize,frame=single]
TASK: IMPROVE. This {net} is healthy and fully trained (validation mDS {start:.2f}).
    Improve its validation mDS by editing its weights. Retraining is not available.
\end{Verbatim}
\paragraph{Improvement (targeted).}
\begin{Verbatim}[fontsize=\scriptsize,frame=single]
TASK: TARGETED IMPROVEMENT. This {net} is healthy and fully trained (validation mDS
    {start:.2f}). Improve it by editing its weights; retraining is not available. Work
    in rounds: (1) call error_profile (and view_predictions) to find ONE specific,
    recurring failure (for example {failure_examples}); (2) state which layers you
    believe cause it and why; (3) edit only those, evaluate, and keep the edit only if
    it helps; (4) re-profile and repeat for the next failure (at most 3 rounds). In your
    submission, name each failure you targeted, the layers you changed, and the measured
    effect.
\end{Verbatim}
\paragraph{Compression.}
\begin{Verbatim}[fontsize=\scriptsize,frame=single]
TASK: COMPRESS. Make this {net} smaller and faster for an edge device while keeping
    accuracy. Target: at most {target_gflops} GFLOPs (now
    {start_gflops:.2f}){params_text} with the smallest possible loss of validation mDS
    (now {start:.2f}). Retraining is not available. A submission that misses the target
    counts as a failure.
\end{Verbatim}
\paragraph{Adaptation.}
\begin{Verbatim}[fontsize=\scriptsize,frame=single]
TASK: ADAPT TO NEW CONDITIONS. This {net} was trained on {source_text} (validation mDS
    {healthy:.2f} there). It is now deployed on {target_text}, where it scores
    {start:.2f}. Improve its mDS on these new images by editing its weights. The
    evaluations, error profiles and prediction views use labelled images of the new
    condition. Retraining is not available.
\end{Verbatim}
\paragraph{Improvement follow-up starting from logit-bias tuning.} The following sentence was appended to the general improvement description:
\begin{Verbatim}[fontsize=\scriptsize,frame=single]
Its output-layer biases have already been tuned per class by an automatic search (logit-
    bias tuning); this tuned network is your starting point (version 0). Improve it
    further.
\end{Verbatim}
\subsection{Description of the network}\label{app:net}
\paragraph{Binary networks (CRACK500).} \texttt{\{net\}} = ``crack-segmentation network'', \texttt{\{source\_text\}} = ``clean CRACK500 images''; \texttt{\{model\_text\}}:
\begin{Verbatim}[fontsize=\scriptsize,frame=single]
Input: an RGB image (448x448, ImageNet-normalised). Output: crack logits [1,1,448,448];
    a pixel is a crack where
sigmoid(logit) >= 0.5. Metric: mDS = mean per-image Dice score (%) on the validation
    images.
\end{Verbatim}
Failure examples used in the targeted improvement task: ``missed thin cracks, false-alarm blobs on joints or texture, thick or blurry crack boundaries''. Error profile contents: ``thin vs thick crack recall, missed cracks, false-alarm blobs,  boundary errors, worst images''.

\paragraph{Networks of the ten datasets of the across-domain part.} \texttt{\{net\}} = ``segmentation network for $\langle$dataset description$\rangle$'', \texttt{\{source\_text\}} = ``clean images from its training dataset''; \texttt{\{model\_text\}} (with the image size, number of classes and class names of each dataset):
\begin{Verbatim}[fontsize=\scriptsize,frame=single]
Input: an RGB image ({size}x{size}, ImageNet-normalised). Output: logits
    [1,{C},{size},{size}], one channel per class; each pixel gets the class with the
    largest logit (argmax).
Classes (channel: name): 0: <name>, 1: <name>, ...
Metric: mDS = per-image mean Dice (%) over the classes present in that image's label or
    prediction, averaged over the validation images (pixels labelled 255 are ignored);
    mIoU (dataset-level mean IoU over classes) is also reported.
\end{Verbatim}
Failure examples: ``one class often predicted as another, a rare class that is missed, false alarms of a class in images where it does not occur, errors along class boundaries''. Error profile contents: ``per-class recall, precision and IoU, the most common confusions between classes,  false alarms of absent classes, missed classes, boundary errors, worst images''. For the adaptation task, \texttt{\{target\_text\}} is the description of the image condition, i.e.\ ``aerial drone images: low resolution (1/3 scale), motion blur and JPEG compression'', ``phone-camera images: sensor noise, slight defocus blur and strong JPEG compression'' or ``images taken in poor lighting: dark, low contrast, with sensor noise''.

\subsection{Messages that start and continue a run}\label{app:msg}
\noindent First message:
\begin{Verbatim}[fontsize=\scriptsize,frame=single]
Start. Inspect the model, form hypotheses, edit, evaluate, and submit.
\end{Verbatim}
Message at the start of each further session (up to eight sessions of up to 30 turns):
\begin{Verbatim}[fontsize=\scriptsize,frame=single]
Continue (session {n}). You are at version {v}; evaluations used {used}/{budget}; best
    validation so far: {best}. Submit when you are done.
\end{Verbatim}

\subsection{Tool definitions}
\noindent In addition to the system prompt, each tool was declared to the model with the following short description (the parameters are given in brackets).
\begin{Verbatim}[fontsize=\scriptsize,frame=single]
list_layers()
    All layers with parameter shapes and summary statistics.
layer_detail(module)
    Detailed statistics of one layer (per-channel norms, BatchNorm statistics, values).
read_weights(module, param, start, count)
    Raw numbers of one tensor (flattened, up to 1024).
activation_stats(n_images)
    Every layer's output statistics on a few validation images (1 evaluation).
run_edit(code, note)
    Run Python that inspects or changes `model` in place (no gradients).
evaluate()
    Validation mDS etc. of the current version (1 evaluation).
view_predictions(which, n)
    Prediction overlays on validation images: which='worst' or 'spread' (1 evaluation).
prune_channels(module, channels, note)            [compression only]
    Remove output channels of one Conv2d (dependent layers are adjusted).
prune_ratio(ratios, note)                         [compression only]
    Remove a fraction of each named Conv2d's lowest-L1 output channels.
error_profile()                                   [improvement and adaptation only]
    Where the current version fails on the validation images (1 evaluation).
recalibrate_normalisation(layers, note)           [adaptation follow-up only]
    Re-estimate BatchNorm running statistics from 200 unlabelled images of the new
    condition (all BatchNorm layers, or only those named). New version (1 evaluation).
revert(version)
    Return to an earlier version (0 = as given).
submit(version, explanation)
    Submit one version as your final answer, with your explanation.
\end{Verbatim}

\section{Examples of the maintenance tasks}\label{app:examples}
\setcounter{figure}{0}\setcounter{table}{0}
\noindent Fig.~\ref{fig:qual_crack} shows examples of four tasks on the CRACK500 networks, and Figs.~\ref{fig:app_repair}--\ref{fig:app_compress} show examples of repair, quantisation at 3 bits and compression on all ten datasets of the across-domain part. For each dataset or task, the case shown is the median of the cases in which the agent outperformed the best baseline by more than 0.5 mDS (adaptation to poor lighting and quantisation at 3 bits have one case per dataset). Within that case, the image was chosen among the test images that contain at least two classes, are at least 10\% labelled and on which the agent was better than the baseline (and, except in compression, than the starting network), preferring images on which the agent scored at least 90 and, among these, one with a large margin over the baseline; when no such image existed, the highest-scoring one was used. The figures therefore illustrate the agent's successes rather than its average behaviour, which is reported in Tables~\ref{tab:11}--\ref{tab:search} and Table~\ref{tab:supp}. Colours denote the classes of each dataset (black: first class, usually background); the number in each panel is the Dice score of that image, with the higher of the baseline and the agent in bold when they differ by more than 0.5.

Scores on LoveDA are lower in every figure because land-cover segmentation on this dataset is difficult even for the healthy network, which reached only about 36 mDS on the test set (Supplementary Table S1, \ref{app:supp}): its satellite images at 0.3\,m resolution mix urban and rural scenes, in which the same class, such as buildings or agricultural land, looks very different, many objects are small and the classes are strongly imbalanced~\cite{Wang2021LoveDA}. The network also has the compact m4 architecture, designed for crack segmentation, with only its output layer changed, and no larger network was tested on this dataset. The low scores are therefore already present before any edit and are not caused by the agent, which was also better than the baseline in most LoveDA cases (e.g.\ 27.1 against 14.9 mDS in compression and 21.3 against 16.2 mDS in quantisation at 3 bits; Table~\ref{tab:supp}).

\begin{figure}[!htbp]
\centering
\includegraphics[width=0.55\textwidth]{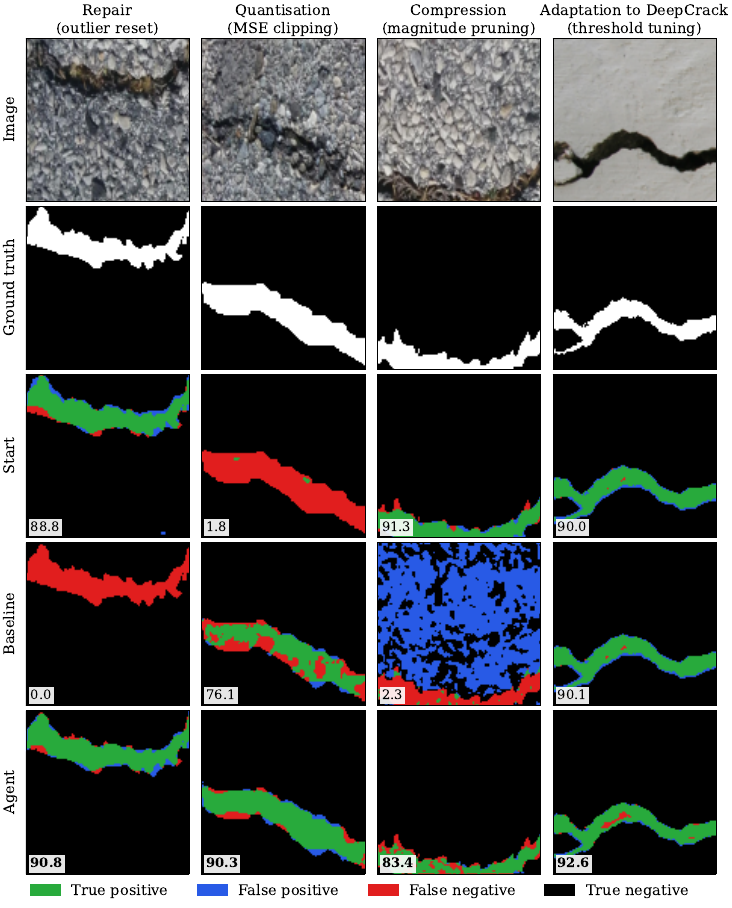}
\caption{Examples of four tasks on the CRACK500 networks (adaptation: DeepCrack images); baseline in brackets. Green: true positive; blue: false positive; red: false negative; black: true negative. Numbers: Dice score of the image, best of each column in bold. Compression: start = uncompressed network.}
\label{fig:qual_crack}
\end{figure}

\begin{figure}[!htbp]
\centering
\includegraphics[width=\textwidth]{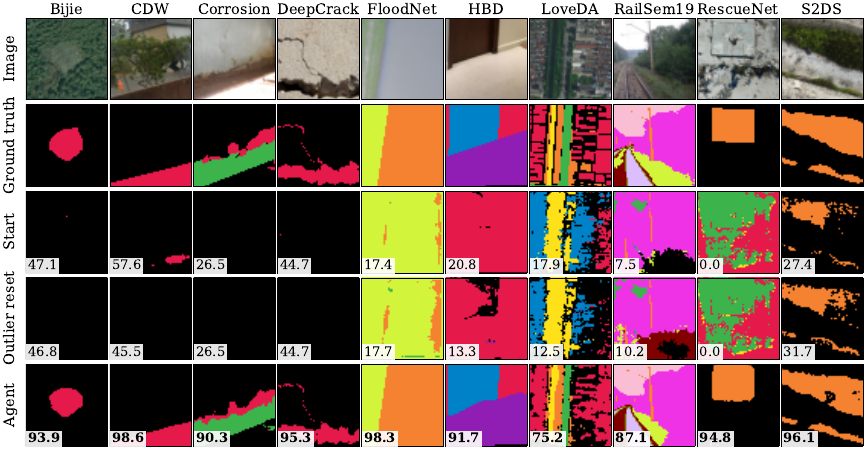}
\caption[Examples of repair on the ten datasets]{Repair on the ten datasets of the across-domain part: starting (damaged) network, normalisation outlier reset and agent. S2DS images are reproduced with permission of the authors~\cite{Benz2022S2DS}.}
\label{fig:app_repair}
\end{figure}

\begin{figure}[!htbp]
\centering
\includegraphics[width=\textwidth]{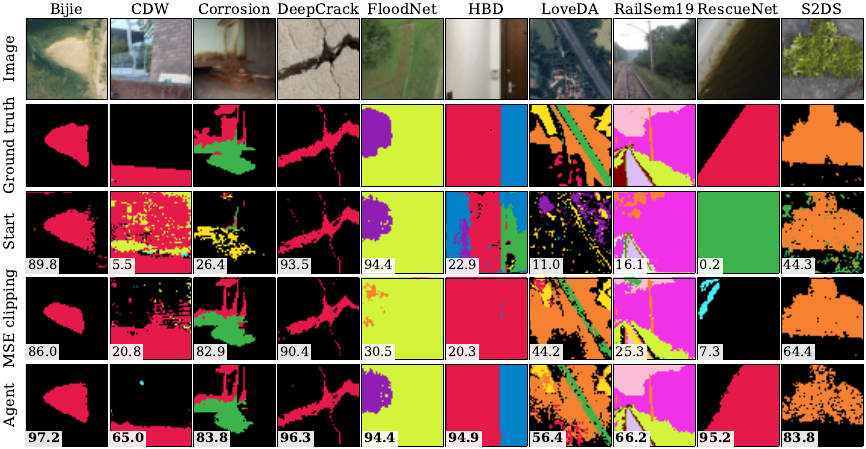}
\caption[Examples of 3-bit quantisation on the ten datasets]{Quantisation to 3 bits on the ten datasets of the across-domain part: round-to-nearest quantisation (start), MSE clipping and agent. On FloodNet, the agent submitted the starting network unchanged. S2DS images are reproduced with permission of the authors~\cite{Benz2022S2DS}.}
\label{fig:app_quant}
\end{figure}

\begin{figure}[!htbp]
\centering
\includegraphics[width=\textwidth]{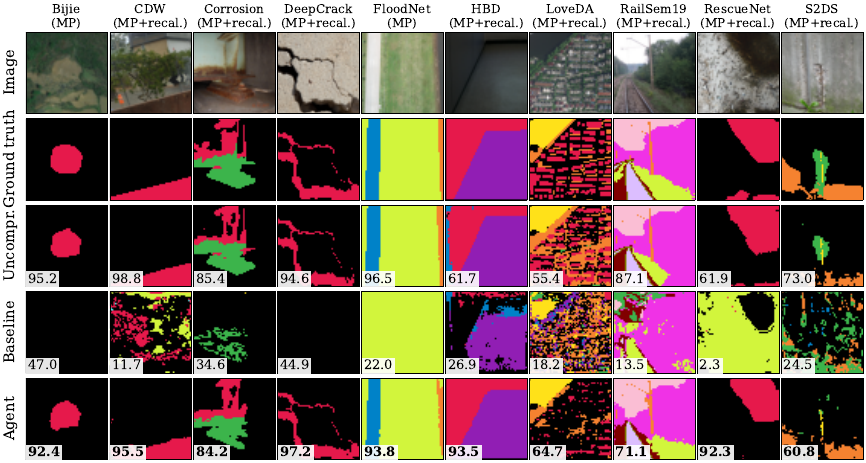}
\caption[Examples of compression on the ten datasets]{Compression to half the computation on the ten datasets: uncompressed network (Uncompr., for reference), the better of magnitude pruning with and without recalibration (MP, MP+recal.), and agent. Compression usually costs some accuracy, so the agent is compared with the baseline rather than with the uncompressed network. S2DS images are reproduced with permission of the authors~\cite{Benz2022S2DS}.}
\label{fig:app_compress}
\end{figure}

\section{Supplementary data}\label{app:supp}
\setcounter{figure}{0}\setcounter{table}{0}
\noindent Supplementary Table S1, a spreadsheet in the repository of this study (see Data availability), lists the per-case results on the ten datasets of the across-domain part: one row for every dataset, task, case and method (450 rows), with the healthy, starting and final test mDS, the final test mIoU, the validation and check-half mDS, the GFLOPs and parameters of the submitted network, and, for agent runs, the number of evaluations and the cost. Repair cases whose planted fault had no effect, and which were therefore not run, are included and marked as skipped. The sheet ``S1b random search'' gives the evaluation-matched random search of Section~\ref{sec:search} on the same datasets, with the agent's result for each case alongside.
Table~\ref{tab:supp} summarises it per dataset.

\begin{table}[H]
\centering
\footnotesize
\setlength{\tabcolsep}{3pt}
\caption{Per-dataset summary of Supplementary Table S1 (test mDS). Repair: networks restored by the agent / by the outlier reset (cases run). Other columns: agent / best baseline; adaptation uses the agent with the recalibration tool. Bold: better by more than 0.5 mDS.}
\label{tab:supp}
\resizebox{\textwidth}{!}{%
\begin{tabular}{lcccccccc}
\toprule
 & & \multicolumn{2}{c}{Quantisation} & & & \multicolumn{3}{c}{Adaptation} \\
\cmidrule(lr){3-4}\cmidrule(lr){7-9}
Dataset & Repair & 3-bit & 4-bit & Compression & Improvement & Drone & Phone & Poor lighting \\
\midrule
Bijie & 6 / 1 (7) & \textbf{92.0} / 90.6 & 91.5 / 91.3 & \textbf{89.3} / 85.3 & 92.9 / 92.7 & 91.2 / 91.0 & \textbf{91.6} / 90.5 & \textbf{92.1} / 87.9 \\
CDW & 4 / 1 (6) & \textbf{17.1} / 12.1 & \textbf{25.2} / 17.9 & \textbf{12.2} / 9.6 & \textbf{36.9} / 29.5 & \textbf{22.8} / 22.2 & 21.7 / \textbf{23.6} & 22.5 / 22.4 \\
Corrosion & 4 / 1 (6) & 52.5 / 52.4 & \textbf{50.9} / 48.1 & \textbf{43.7} / 27.4 & 53.9 / \textbf{56.0} & 51.6 / \textbf{54.9} & 50.8 / \textbf{53.6} & 47.1 / 47.1 \\
DeepCrack & 5 / 1 (6) & \textbf{89.7} / 86.5 & 90.4 / 90.2 & \textbf{87.5} / 48.9 & 90.6 / 90.6 & 90.1 / 90.6 & 89.7 / \textbf{90.3} & 89.7 / 90.2 \\
FloodNet & 6 / 1 (8) & 29.7 / \textbf{36.5} & \textbf{53.8} / 50.6 & \textbf{44.4} / 21.4 & 64.6 / 64.5 & \textbf{54.1} / 45.3 & \textbf{54.0} / 52.3 & \textbf{53.3} / 48.3 \\
HBD & 8 / 1 (8) & \textbf{45.0} / 31.2 & 49.2 / 49.7 & \textbf{36.9} / 23.3 & \textbf{54.4} / 53.5 & \textbf{50.3} / 49.7 & \textbf{47.6} / 39.6 & \textbf{47.3} / 45.7 \\
LoveDA & 6 / 1 (7) & \textbf{21.3} / 16.2 & \textbf{35.0} / 27.2 & \textbf{27.1} / 14.9 & 36.4 / 35.9 & \textbf{32.4} / 30.4 & \textbf{23.4} / 22.2 & \textbf{26.4} / 25.0 \\
RailSem19 & 5 / 1 (7) & \textbf{37.6} / 16.7 & \textbf{45.3} / 41.6 & \textbf{30.8} / 10.1 & 48.5 / \textbf{49.6} & \textbf{45.5} / 44.1 & \textbf{42.3} / 40.4 & \textbf{42.7} / 41.5 \\
RescueNet & 5 / 1 (7) & \textbf{30.1} / 22.0 & \textbf{40.4} / 29.6 & \textbf{32.4} / 17.0 & \textbf{54.5} / 49.4 & \textbf{49.9} / 41.1 & 39.2 / \textbf{42.8} & \textbf{44.6} / 41.8 \\
S2DS & 7 / 1 (8) & \textbf{56.3} / 34.1 & \textbf{69.4} / 58.6 & \textbf{44.9} / 20.1 & 73.7 / 73.9 & 66.3 / \textbf{67.5} & \textbf{68.1} / 65.5 & \textbf{66.1} / 60.3 \\
\midrule
All & 56 / 10 (70) & & & & & & & \\
\bottomrule
\end{tabular}}
\end{table}

\bibliographystyle{unsrt}
\bibliography{ref}

\end{document}